\documentclass[letterpaper]{article}
\usepackage[ccby]{aaai2027}
\usepackage[hyphens]{url}
\usepackage{graphicx}
\usepackage{natbib}
\usepackage{caption}
\usepackage[table]{xcolor}
\usepackage{amsmath}
\usepackage{amssymb}
\usepackage{booktabs}
\usepackage{multirow}
\usepackage{tabularx}
\usepackage{array}
\usepackage{enumitem}
\usepackage{algorithm}
\usepackage{algpseudocode}
\usepackage{listings}
\usepackage{placeins}
\newlength{\DFARtablewidth}
\makeatletter
\newcommand{\DFARrowshade}{%
  \smash{\rlap{\color{gray!12}%
    \rule[-\dp\@arstrutbox]{\DFARtablewidth}%
      {\dimexpr\ht\@arstrutbox+\dp\@arstrutbox\relax}}}}

\newcommand{\DFARDeferredThanks}[1]{%
  \begingroup\let\@makefnmark\@empty\thanks{#1}\endgroup}
\makeatother
\title{DFAR: Demonstration-Free Agentic Reinforcement Learning with Curriculum Reward for Visually-Rich Document Question Answering}
\author{
Wenxuan Zhao\textsuperscript{\rm 1,2,3}\equalcontrib,
Xin Wei\textsuperscript{\rm 4}\equalcontrib,
Zhiyu Lin\textsuperscript{\rm 4}\corresponding,
Rongkang Wang\textsuperscript{\rm 1,2,3},
Hongbo Sun\textsuperscript{\rm 4}\\
Han Fang\textsuperscript{\rm 4},
Jinglin Xu\textsuperscript{\rm 5},
Ye Yuan\textsuperscript{\rm 4},
Zhongjiang He\textsuperscript{\rm 4},
Hao Sun\textsuperscript{\rm 4}\corresponding
}
\affiliations{
\textsuperscript{\rm 1}CASIA, \textsuperscript{\rm 2}UCAS, \textsuperscript{\rm 3}ZGCA, \textsuperscript{\rm 4}XingChen-AGI, \textsuperscript{\rm 5}USTB
}
\begin{document}
\maketitle
\begin{abstract}
Visually rich document question answering requires fine-grained evidence from text, figures, tables, and cross-page structures in long documents, often requiring a model to compose page retrieval, region cropping, and OCR actions with explicit prerequisites. Because high-quality expert tool-use trajectories are costly and non-unique, cold-start reinforcement learning driven only by final-answer rewards tends to produce invalid calls and inefficient exploration. We introduce DFAR, a reinforcement learning framework for visually rich document question answering that requires no expert tool-use trajectories. DFAR formulates the task as an evidence-constrained multi-step decision process in which local perception actions may operate only on pages exposed by prior interactions, ensuring both executability and consistent evidence provenance. DFAR further employs a curriculum reward that progresses from action executability to evidence relevance and answer correctness, guiding the policy from valid interaction to effective evidence acquisition and answering. Experiments on ViDoSeek, SlideVQA, and MMLongBench show that DFAR achieves the best compared results on all three benchmarks, improving over the Qwen3-VL-8B backbone by an average of 16.72\% and surpassing the strongest compared baseline by 2.17\%.
\end{abstract}
\begin{links}
\link{Code}{https://github.com/Zenithwaltzxystus/DFAR}
\end{links}

\begin{figure}[!t]
  \centering
  \includegraphics[width=0.98\linewidth]{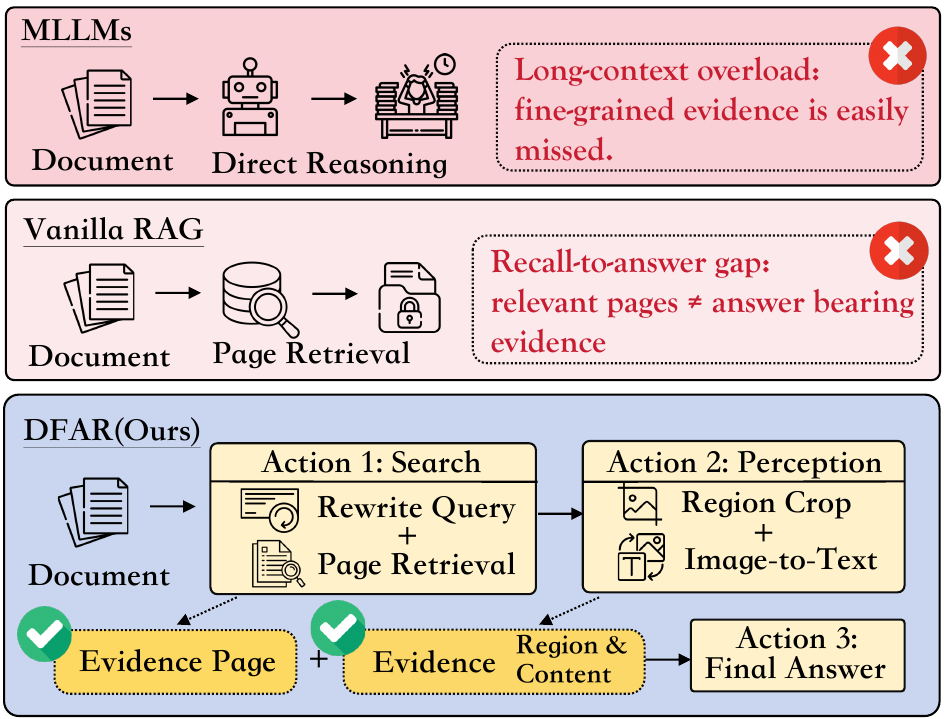}
  \caption{Comparison of document evidence acquisition paradigms. DFAR progressively acquires page-level and local evidence to close the recall-to-answer gap.}
  \label{fig:introduction}
\end{figure}

\begin{figure*}[!t]
  \centering
  \includegraphics[width=0.98\textwidth,height=0.31\textheight,keepaspectratio]{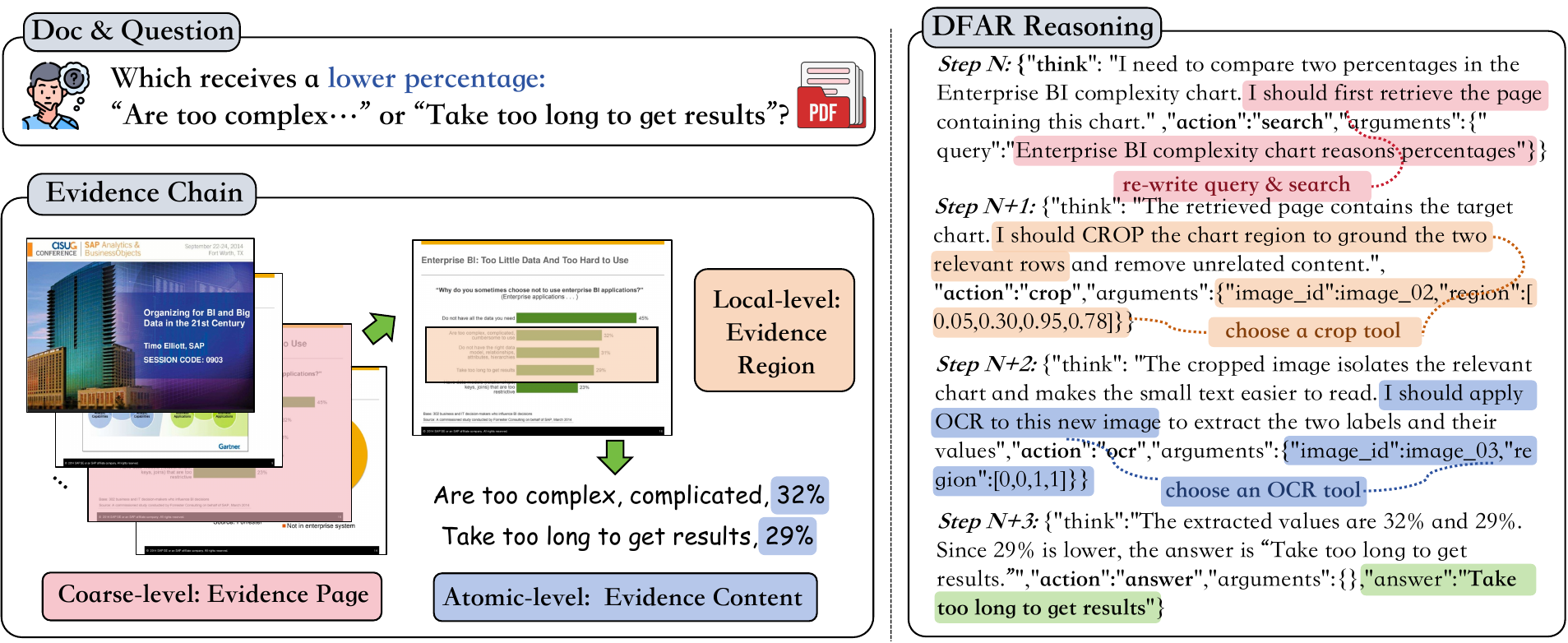}
  \caption{Illustration of DFAR's coarse-to-fine interaction, progressing from page retrieval to local perception and atomic evidence before answering.}
  \label{fig:example}
\end{figure*}

\section{Introduction}

Advances in multimodal large language models (MLLMs) allow users to query document content directly through natural language, making Document Visual Question Answering (DocVQA) an important multimodal understanding task~\cite{mathew2021docvqa}. Real-world documents, however, combine text, tables, figures, and complex layouts with long contexts, cross-page evidence, and dense local visual information~\cite{tito2023hierarchical,van2023document,blau2024gram,ma2024mmlongbench}. Answering directly from full-page images or long contexts therefore makes it difficult to balance computational efficiency and fine-grained perception. Visual RAG narrows the search space by retrieving candidate pages~\cite{choM3DocRAGMultimodalRetrieval2024,tanaka2025vdocrag}, but page recall does not guarantee answer-bearing evidence: a model may still fail to localize a region, read exact text, or connect information across pages. This creates a substantial \emph{recall-to-answer gap}, as illustrated in Figure~\ref{fig:introduction}. Recent iterative visual RAG and visual-tool reasoning methods show that actively invoking retrieval, crop, and OCR can help close this gap~\cite{wang2025vidorag,suOpenThinkIMGLearningThink2025,wangvrag,wang2026agenticocrparsingneedefficient}.

A further challenge is learning to compose these actions without expert tool-use trajectories. A question may admit multiple valid retrieval, crop, and OCR paths; annotating one canonical trajectory is expensive and can restrict the policy to a narrow set of behaviors. Existing methods commonly initialize policies with process annotations, imitation learning, or evidence-page supervision~\cite{xiongDocR1EvidencePageGuided2025,yu2025docthinker}. Yet document actions have explicit prerequisites: local perception can operate only on retrieved or otherwise exposed pages, and the model should answer only after acquiring sufficient evidence. With final-answer rewards alone, an early policy tends to produce invalid structured calls and inefficient exploration, while a larger action space compounds the difficulty. We therefore ask: \emph{Can a single MLLM learn an executable, effective, and generalizable document evidence acquisition policy from a cold start, without expert tool-use trajectories?}

To address this question, we propose \textbf{DFAR}, a reinforcement learning framework that models document question answering as a constrained Retrieve--Perception--Answer decision process. Here, \texttt{search} retrieves pages, \texttt{crop} and \texttt{ocr} acquire local evidence, and \texttt{answer} explicitly terminates the interaction. Figure~\ref{fig:example} illustrates this coarse-to-fine process. DFAR's evidence gate permits local tools to operate only on previously exposed pages, ensuring executable actions and consistent evidence provenance. Training requires no task-specific tool-use SFT: DFAR constructs trajectory-level rewards from question--answer annotations, page-relevance signals, and tool observations, then progressively shifts the optimization focus from action executability to evidence relevance and answer correctness. The policy thereby learns valid interaction before effective evidence acquisition and answering.

We evaluate DFAR on ViDoSeek, SlideVQA, and MMLongBench against general-purpose MLLMs, visual RAG systems, tool-augmented VLMs, and document agents. DFAR achieves the best compared results on all three benchmarks, improving over its Qwen3-VL-8B backbone by an average of 16.72\% and surpassing the strongest compared baseline by 2.17\%. Ablations further show that adding \texttt{crop} and \texttt{ocr} under a fixed reward yields only limited gains, whereas curriculum training substantially improves accuracy and reduces invalid calls. Thus, tool count alone does not produce capability; a heterogeneous tool space becomes useful only after the policy learns executable and evidence-relevant interaction.

Our contributions are summarized as follows:
\begin{itemize}[leftmargin=*]
    \item We formulate visually rich document question answering as a cold-start sequential decision problem without expert tool-use trajectories and explicitly model the prerequisite dependence of local perception on previously exposed evidence.
    \item We introduce DFAR, which combines an evidence-gated action space with a curriculum progressing from action executability to evidence relevance and answer correctness, learning an end-to-end tool policy without task-specific tool-use SFT.
    \item Extensive experiments show that DFAR unlocks the value of an expanded tool space and delivers consistent gains across multi-page, fine-grained, and heterogeneous-evidence settings.
\end{itemize}

\section{Related Work}
\label{sec:related}

\begin{figure*}[t]
  \centering
  \includegraphics[width=0.98\textwidth,height=0.34\textheight,keepaspectratio]{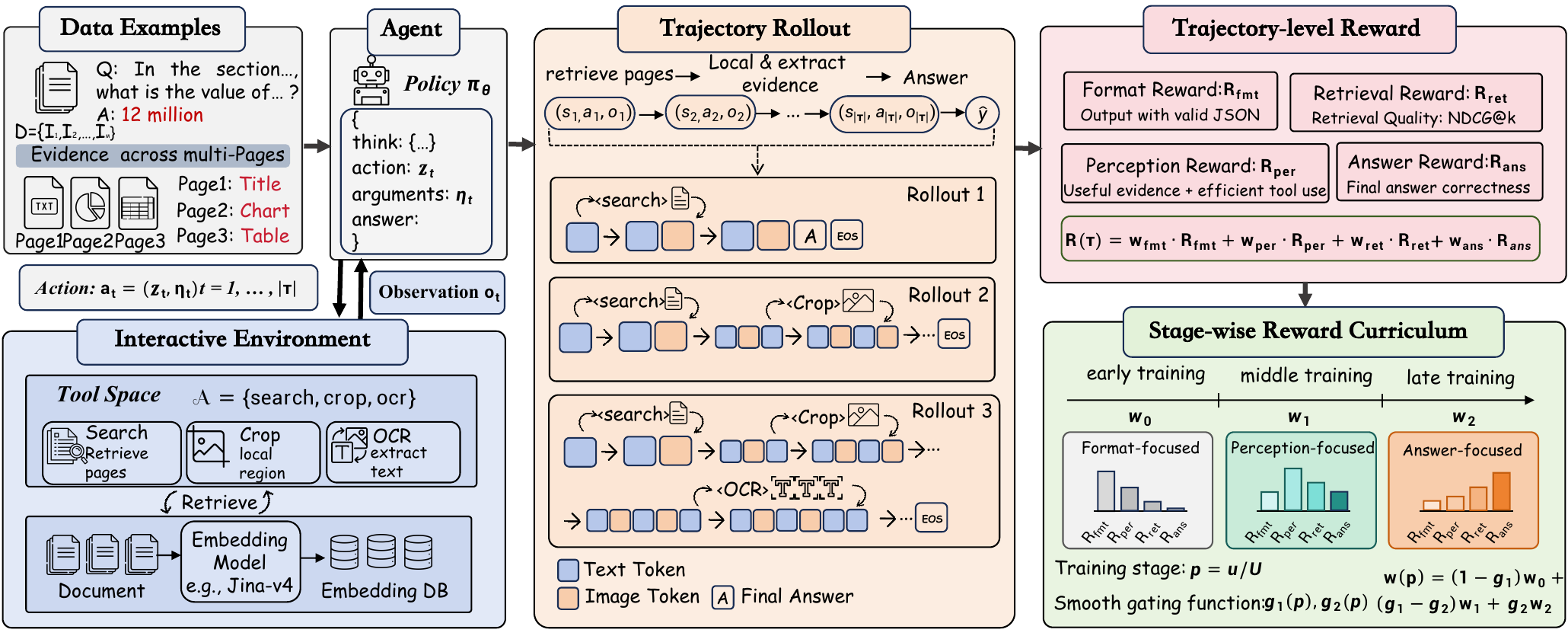}
  \caption{DFAR overview: evidence gating restricts local tools to exposed pages, while curriculum rewards progress from executability to evidence relevance and answer correctness.}
  \label{fig:framework}
\end{figure*}

\paragraph{Evidence acquisition from visually rich documents.}
Text-based document RAG depends heavily on OCR and can discard layout and visual cues. Visual RAG instead retrieves page images or visual embeddings, reducing the context presented to an MLLM while preserving tables, charts, and page structure~\cite{choM3DocRAGMultimodalRetrieval2024,tanaka2025vdocrag,dongBenchmarkingRetrievalAugmentedMultimodal2025}. However, retrieving a relevant page does not ensure that the model can locate a small answer-bearing region or combine evidence across pages. Agentic systems address this gap through iterative retrieval and inspection. MDocAgent assigns document understanding to specialized roles~\cite{han2025mdocagent}; ViDoRAG, SlideAgent, and DocAgent organize coarse-to-fine analysis through predefined multi-agent or hierarchical workflows~\cite{wang2025vidorag,jinSlideAgentHierarchicalAgentic2025,sun2025docagent}. Thus, the high-level retrieve--inspect--answer decomposition is already established. Our contribution is not this decomposition itself, but a way to learn its interdependent decisions in a single policy without expert tool trajectories or an externally scripted execution graph.

\paragraph{Reinforcement learning for multimodal tool use.}
Recent work uses reinforcement learning to acquire visual operations such as searching, grounding, cropping, and OCR~\cite{maOneRLSee2025a,suOpenThinkIMGLearningThink2025,wangvrag}. Document-oriented methods further introduce evidence-page rewards, region supervision, or scoped credit assignment~\cite{xiongDocR1EvidencePageGuided2025,yu2025docthinker,sunVisRAG20EvidenceGuided2025}, while AgenticOCR learns sequential visual parsing actions~\cite{wang2026agenticocrparsingneedefficient}. These studies establish the value of tool-augmented reasoning, but cold-start learning becomes difficult when the action space mixes retrieval, local perception, and termination: final-answer rewards rarely expose why an early call failed, whereas expert traces are expensive and non-unique. DFAR targets this learning problem. It couples evidence-gated actions with a curriculum that shifts supervision from executable interaction, through answer-relevant evidence acquisition, to end-task correctness. The distinction is therefore in how a heterogeneous document tool policy is learned, rather than in introducing another fixed tool pipeline.

\section{Method}
\label{sec:method}

\paragraph{Overview.}
DFAR learns a document evidence-acquisition policy from question--answer annotations, page-relevance signals, and observations returned by external tools. It uses neither task-specific expert action trajectories nor action-level supervised fine-tuning. The core challenge is dependency-induced cold start: local perception is useful only after retrieval exposes a valid page, but a final-answer reward alone cannot reveal whether failure arose from malformed interaction, missed retrieval, weak perception, or incorrect reasoning. As illustrated in Figure~\ref{fig:framework}, DFAR addresses this problem through an evidence-gated interaction protocol, decomposed trajectory rewards, and a dependency-aware reward curriculum.

\subsection{Problem Setup and Supervision Boundary}
\label{subsec:formulation}

Each instance is $(q,D,y^*,P^*)$, where $q$ is a question, $D=\{I_m\}_{m=1}^{M}$ is an $M$-page document, $y^*$ is the reference answer, and $P^*$ contains page-level relevance labels. The policy interacts with an external environment for at most $T=12$ decisions; the full document is never placed in its context. At step $t$,
\begin{equation}
\begin{aligned}
s_t&=(q,\mathcal H_{t-1},\mathcal E_{t-1}),\\
a_t&=(u_t,\eta_t),\quad
u_t\in\{\texttt{search},\texttt{crop},\texttt{ocr},\texttt{answer}\},
\end{aligned}
\label{eq:decision_process}
\end{equation}
where $\mathcal H_{t-1}$ stores previous action--observation pairs and $\mathcal E_{t-1}$ stores exposed evidence. A trajectory $\tau=(s_1,a_1,o_1,\ldots,s_L,a_L,o_L)$ ends at $L\leq T$ only after a valid $\texttt{answer}(\hat y)$; otherwise it runs to the horizon.

DFAR uses $(y^*,P^*)$ only to score policy-generated trajectories. It receives no reference action, tool order, query rewrite, crop region, OCR call, or stopping step. Thus, it removes expert trajectory supervision without claiming label-free training.

\subsection{Evidence-Gated Interaction Protocol}
\label{subsec:interaction}

\paragraph{Tool interface.}
The interface separates global retrieval from local perception. $\texttt{search}(r)$ retrieves page images using a rewritten query $r$ (top-5 initially and top-1 thereafter); $\texttt{crop}(i,b)$ preserves the visual content of normalized region $b$ on page $i$; $\texttt{ocr}(i,b)$ converts that region to text; and $\texttt{answer}(\hat y)$ terminates the trajectory. Each decision is serialized as one JSON object with \texttt{think}, \texttt{action}, \texttt{arguments}, and \texttt{answer} fields.

\paragraph{Evidence gating and execution.}
Let $\mathcal I_t$ be the pages already exposed in $\mathcal E_{t-1}$ and $\mathcal B(i)$ the admissible regions on page $i$. Local actions are restricted to
\begin{equation}
\mathcal A_t^{\mathrm{per}}=
\{u(i,b)\mid u\in\{\texttt{crop},\texttt{ocr}\},
i\in\mathcal I_t,\ b\in\mathcal B(i)\}.
\label{eq:local_actions}
\end{equation}
A validator $v_t=\Psi(s_t,a_t)$ checks serialization and arguments: search needs a nonempty query, local actions must reference an exposed page and valid box, and answer needs a parseable non-null answer. An invalid call consumes one decision and returns a corrective observation, but it is neither resampled nor treated as terminal. A valid call returns $o_t=\mathcal F(D,s_t,a_t)$ and updates
\begin{equation}
\mathcal H_t=\mathcal H_{t-1}\oplus(a_t,o_t),\qquad
\mathcal E_t=\mathcal E_{t-1}\cup\Gamma(u_t,o_t),
\label{eq:update}
\end{equation}
where $\Gamma$ records each returned page, crop, or OCR text with its provenance. Only acquired evidence enters the history, controlling context growth while preserving the option to reformulate a query or inspect another region.

\begin{algorithm}[!t]
\caption{Curriculum-guided DFAR optimization}
\label{alg:dfar}
\small
\begin{algorithmic}[1]
\Require Data $\mathcal D$, policy $\pi_\theta$, environment $\mathcal F$
\Require Reward profiles $\{\mathbf w_j\}_{j=0}^{2}$, group size $G$, horizon $T$
\For{update $u=1,\ldots,U$}
  \State $p\gets u/U$; compute gates $g_1(p),g_2(p)$
  \State $\mathbf w(p)\gets(1-g_1)\mathbf w_0+(g_1-g_2)\mathbf w_1+g_2\mathbf w_2$
  \State Sample $(q,D,y^*,P^*)\sim\mathcal D$
  \For{$g=1,\ldots,G$}
    \State $\tau^{(g)}\gets\textsc{Rollout}(\pi_\theta,\mathcal F,\Psi;q,D,T)$
    \State Evaluate $(R_{\mathrm{fmt}},R_{\mathrm{ret}},R_{\mathrm{per}},R_{\mathrm{ans}})$
    \State $R^{(g)}\gets\mathbf w(p)^\top
    [R_{\mathrm{fmt}},R_{\mathrm{ret}},R_{\mathrm{per}},R_{\mathrm{ans}}]$
  \EndFor
  \State Group-normalize $\{R^{(g)}\}_{g=1}^{G}$ to obtain $\{A^{(g)}\}_{g=1}^{G}$
  \State Update $\theta$ with clipped GRPO
\EndFor
\end{algorithmic}
\end{algorithm}

\stepcounter{table}

\begin{table*}[t]
\centering
\footnotesize
\setlength{\tabcolsep}{3.5pt}
\renewcommand{\arraystretch}{1.08}
\setlength{\DFARtablewidth}{\linewidth}
\begin{tabularx}{\linewidth}{@{}>{\raggedright\arraybackslash}X c c c c c c c c c@{}}
\toprule
\textbf{Method} & \textbf{Size} & \textbf{RAG} & \textbf{Vis. Tools} & \textbf{Trace SFT} & \textbf{RL Pol.} & \textbf{ViDoSeek} & \textbf{SlideVQA} & \textbf{MMLongBench} & \textbf{Overall} \\
\midrule
\multicolumn{10}{@{}l}{\textcolor{gray}{\textit{General-Purpose Vision--Language Models without Explicit Evidence Acquisition}}} \\
Qwen3-VL~\cite{Bai2025Qwen3VLTR} & 8B & & & & & 51.13 & 44.89 & 27.22 & 46.08 \\
InternVL3.5~\cite{wang2025internvl3} & 8B & & & & & 52.54 & 40.29 & 18.32 & 42.05 \\
Qwen3.5-VL~\cite{Bai2025Qwen3VLTR} & 9B & & & & & 51.01 & 45.14 & 28.20 & 46.45 \\
Step3-VL~\cite{huang2026step3} & 10B & & & & & 49.30 & 45.10 & 24.77 & 44.72 \\
\midrule
\multicolumn{10}{@{}l}{\textcolor{gray}{\textit{Specialized Retrieval-Augmented and Tool-Using Models for Document Reasoning}}} \\
Q-RAG~\cite{sorokin2025qraglongcontextmultistep} & 8B & $\checkmark$ & & & & 63.66 & 62.84 & 27.81 & 56.44 \\
MetaEmbed~\cite{xiao2025metaembedscalingmultimodalretrieval} & 7B & $\checkmark$ & & & & 66.39 & 58.26 & 28.57 & 56.07 \\
MMSearch-R1~\cite{wu2025mmsearchr1incentivizinglmmssearch} & 7B & $\checkmark$ & & & $\checkmark$ & 67.51 & 62.31 & 29.92 & 58.25 \\
Pixel-Reasoner~\cite{su2025pixel} & 7B & & $\checkmark$ & $\checkmark$ & $\checkmark$ & 67.34 & \underline{65.10} & 27.63 & 59.08 \\
VRAG-RL~\cite{wangvrag} & 7B & $\checkmark$ & $\checkmark$ & $\checkmark$ & $\checkmark$ & 67.51 & 62.38 & 25.34 & 57.12 \\
AgenticOCR~\cite{wang2026agenticocrparsingneedefficient} & 8B & $\checkmark$ & $\checkmark$ & $\checkmark$ & $\checkmark$ & \underline{67.89} & 63.61 & \underline{30.32} & \underline{60.63} \\
\midrule
\DFARrowshade\textbf{DFAR (Ours)} & 8B & $\checkmark$ & $\checkmark$ & & $\checkmark$ & \textbf{71.45} & \textbf{65.89} & \textbf{32.17} & \textbf{62.80} \\
\bottomrule
\end{tabularx}
\caption{QA accuracy (\%) on three benchmarks. \textbf{RAG}: retrieval/search; \textbf{Vis. Tools}: agent-controlled visual operations (e.g., crop/OCR); \textbf{Trace SFT}: supervised warm-up on expert/distilled tool trajectories; \textbf{RL Pol.}: RL-trained tool-use policy. \textbf{Overall} follows the experimental setup. Bold and underlined values indicate the best and second-best results.}
\label{tab:main_results}
\end{table*}

\begin{table*}[t]
\centering
\footnotesize
\setlength{\tabcolsep}{3.5pt}
\renewcommand{\arraystretch}{1.08}
\setlength{\DFARtablewidth}{\linewidth}
\begin{tabular*}{\linewidth}{@{\extracolsep{\fill}}l*{9}{c}@{}}
\toprule
\multirow{2}{*}{\textbf{Method}} & \multicolumn{2}{c}{\textbf{ViDoSeek}} & \multicolumn{2}{c}{\textbf{SlideVQA}} & \multicolumn{5}{c}{\textbf{MMLongBench}} \\
\cmidrule(lr){2-3}\cmidrule(lr){4-5}\cmidrule(lr){6-10}
& Single & Multi & Single & Multi & TXT & TAB & CHA & FIG & LAY \\
\midrule
Qwen3-VL~\cite{Bai2025Qwen3VLTR} & 40.62 & 64.78 & 49.79 & 31.27 & 32.13 & \underline{33.94} & 20.78 & 21.71 & 26.05 \\
Q-RAG~\cite{sorokin2025qraglongcontextmultistep} & 58.91 & 69.82 & 67.21 & \textbf{55.96} & 29.68 & 23.29 & 23.07 & 24.44 & 21.36 \\
MMSearch-R1~\cite{wu2025mmsearchr1incentivizinglmmssearch} & 60.97 & \underline{72.02} & 67.90 & 54.31 & 31.54 & 25.35 & 27.22 & 24.91 & 22.88 \\
Pixel-Reasoner~\cite{su2025pixel} & \underline{64.03} & 71.63 & 68.78 & \underline{54.87} & 30.16 & 23.39 & 26.40 & 25.00 & 26.05 \\
VRAG-RL~\cite{wangvrag} & 62.33 & 71.14 & \underline{69.31} & 43.07 & 26.23 & 26.15 & 24.72 & \underline{25.99} & 21.01 \\
AgenticOCR~\cite{wang2026agenticocrparsingneedefficient} & 63.75 & 71.32 & 68.32 & 51.73 & \underline{33.97} & 26.65 & \underline{27.41} & 24.78 & \underline{26.35} \\
\DFARrowshade\textbf{DFAR (Ours)} & \textbf{69.77} & \textbf{73.64} & \textbf{70.52} & 53.00 & \textbf{34.84} & \textbf{34.76} & \textbf{27.81} & \textbf{26.89} & \textbf{26.77} \\
\bottomrule
\end{tabular*}
\caption{Fine-grained analysis. We report representative baselines and DFAR on single-/multi-hop splits and evidence types. Ranks are computed over all methods in Table~\ref{tab:main_results}. Higher is better.}
\label{tab:main_breakdown}
\end{table*}

\subsection{Trajectory-Level Reward Attribution}
\label{subsec:reward}

To expose failures hidden by an answer-only signal, DFAR scores executability, retrieval, local perception, and final correctness for every self-explored trajectory.

\paragraph{Executability.}
The format reward requires all attempted actions to pass the validator:
\begin{equation}
R_{\mathrm{fmt}}(\tau)=\prod_{t=1}^{L}\mathbb I[v_t=1].
\label{eq:format_reward}
\end{equation}

\paragraph{Answer-relevant perception.}
Let $\mathcal E_{\mathrm{per}}(\tau)$ contain successful crop and OCR observations, and define $\operatorname{sim}_{\phi}(e,y^*)=[1+\cos(\phi(e),\phi(y^*))]/2$. A frozen multimodal encoder $\phi$ scores the most answer-relevant local evidence:
\begin{equation}
R_{\mathrm{use}}(\tau)=
\begin{cases}
\displaystyle\max_{e\in\mathcal E_{\mathrm{per}}(\tau)}
\operatorname{sim}_{\phi}(e,y^*),
& \mathcal E_{\mathrm{per}}(\tau)\neq\varnothing,\\
0, & \text{otherwise}.
\end{cases}
\label{eq:use_reward}
\end{equation}
We use jina-embeddings-v4~\cite{gunther2025jina}, encoding crops with its image branch and OCR/reference answers with its text branch. This signal evaluates acquired evidence without prescribing a reference region or tool sequence. To penalize indiscriminate calls, let $c(\texttt{search})=3$, $c(\texttt{crop})=1$, $c(\texttt{ocr})=2$, and $c(\texttt{answer})=0$. The efficiency factor and adjusted perception reward are
\begin{equation}
\begin{aligned}
R_{\mathrm{eff}}(\tau)
&=\exp\!\left[-\frac{1}{T}\sum_{t=1}^{L}c(u_t)\right],\\
R_{\mathrm{per}}(\tau)&=R_{\mathrm{use}}(\tau)R_{\mathrm{eff}}(\tau).
\end{aligned}
\label{eq:perception_reward}
\end{equation}

\paragraph{Retrieval and answer quality.}
For valid search steps $\mathcal T_s$, retrieval quality is the best page-level ranking score attained along the trajectory:
\begin{equation}
R_{\mathrm{ret}}(\tau)=
\begin{cases}
\displaystyle\max_{t\in\mathcal T_s}\mathrm{nDCG@}K_t(P_t,P^*),
& \mathcal T_s\neq\varnothing,\\
0, & \text{otherwise},
\end{cases}
\label{eq:retrieval_reward}
\end{equation}
where $P_t$ is the returned ranking, $K_t=|P_t|$, and relevance is binary under $P^*$. Duplicate pages are counted only on first exposure. After termination, Skywork-Reward-V2-Llama-3.2-3B scores semantic agreement:
\begin{equation}
R_{\mathrm{ans}}(\tau)=J(\hat y,y^*)\in[0,1],
\label{eq:answer_reward}
\end{equation}
using the question and reference answer as context and $\hat y$ as the assistant response. The sigmoid-normalized scalar is used directly. At normalized training progress $p$, the trajectory return is
\begin{equation}
R(\tau;p)=
\sum_{k\in\{\mathrm{fmt,ret,per,ans}\}}w_k(p)R_k(\tau).
\label{eq:overall_reward}
\end{equation}
Together, these components attribute credit without specifying one canonical tool path.

\subsection{Dependency-Aware Reward Curriculum}
\label{subsec:curriculum}

The rewards reflect a prerequisite chain: an executable call enables retrieval, retrieval exposes inputs for local perception, and grounded evidence supports a correct answer. Applying an answer-dominated mixture at the first update asks an uninitialized policy to solve all stages simultaneously. We instead define three reward profiles $\mathbf w_0,\mathbf w_1,\mathbf w_2$ and interpolate them with two sigmoid gates. The exact profile weights are reported in Table~\ref{supp:tab:reward_hparams} of Appendix~\ref{supp:app:curriculum}. With two epochs, $N_{\mathrm{train}}\approx6.9\mathrm{K}$ examples, and global batch size eight, the number of optimizer updates is $U=\lceil2N_{\mathrm{train}}/8\rceil\approx1.73\times10^3$. For update $u\in\{1,\ldots,U\}$, let $p=u/U$ and
\begin{equation}
\begin{aligned}
g_j(p)&=\left[1+\exp\{-k(p-\tau_j)\}\right]^{-1},
\quad j\in\{1,2\},\\
\mathbf w(p)&=(1-g_1)\mathbf w_0+
(g_1-g_2)\mathbf w_1+g_2\mathbf w_2,
\end{aligned}
\label{eq:curriculum}
\end{equation}
where $\tau_1=0.25$, $\tau_2=0.80$, $k=12$, and $\tau_1<\tau_2$. The early profile emphasizes valid interaction, the middle profile increases retrieval and answer-relevant perception, and the late profile shifts emphasis toward answer correctness and efficient termination. Smooth interpolation avoids abruptly replacing one learning objective with another.

\subsection{Group-Relative Policy Optimization}
\label{subsec:optimization}

For each $(q,D)$, DFAR samples $G=5$ trajectories and normalizes their curriculum-weighted returns:
\begin{equation}
A^{(g)}=
\frac{R(\tau^{(g)};p)-\mu_R}
{\sigma_R+\epsilon_{\mathrm{adv}}},
\label{eq:advantage}
\end{equation}
where $\mu_R$ and $\sigma_R$ are the group statistics. This group-relative comparison favors the more effective self-explored path for the same document.

We optimize the standard clipped GRPO objective~\cite{shao2024deepseekmath} with ratio $\rho_{g,n}=\pi_\theta/\pi_{\mathrm{old}}$:
\begin{equation}
\begin{aligned}
\mathcal L_{\mathrm{GRPO}}(\theta)
={}&-\frac{1}{G}\sum_{g=1}^{G}\frac{1}{|\mathcal M_g|}
\sum_{n\in\mathcal M_g}\Big[
\min\{\rho_{g,n}A^{(g)},\\
&\operatorname{clip}(\rho_{g,n},1-\epsilon,1+\epsilon)A^{(g)}\}
-\beta\widehat D_{\mathrm{KL},g,n}\Big].
\end{aligned}
\label{eq:grpo}
\end{equation}
Here $\mathcal M_g$ includes policy-generated reasoning, tool-call, and answer tokens; prompts and environment observations are masked. We use the $k_3$ KL estimator with a fixed reference policy, $\epsilon=0.2$, and $\beta=0.01$. Algorithm~\ref{alg:dfar} highlights the proposed curriculum rather than expanding the standard environment rollout.

\begin{table*}[!t]
  \centering
  
\noindent
\begin{minipage}[t]{\columnwidth}
  \centering
  
\centering
\footnotesize
\setlength{\tabcolsep}{2pt}
\renewcommand{\arraystretch}{1.08}
\setlength{\DFARtablewidth}{\linewidth}
\begin{tabularx}{\linewidth}{@{}>{\raggedright\arraybackslash}X c c c c c@{}}
\toprule
\textbf{Tool Suite} & \textbf{Reward} & \textbf{Inv.} $\downarrow$ & \textbf{Page Rec.} $\uparrow$ & \textbf{QA Acc.} $\uparrow$ & \textbf{$\Delta$ Acc.} \\
\midrule
\textsc{Search-only} & Fixed & -- & 72.15 & 45.98 & -- \\
\textsc{Search-only} & Curr. & -- & \underline{86.49} & \underline{58.21} & -- \\
\textsc{Full tools} & Fixed & \underline{33.12} & 71.39 & 46.56 & +0.58 \\
\DFARrowshade\textsc{Full tools} & Curr. & \textbf{27.21} & \textbf{87.74} & \textbf{62.80} & \textbf{+4.59} \\
\bottomrule
\end{tabularx}

  \caption{Effect of tool-suite expansion and reward scheduling on page recall, QA accuracy, and invalid calls.}
  \label{tab:tab2}
\end{minipage}\hfill
\begin{minipage}[t]{\columnwidth}
  \centering
  
\centering
\footnotesize
\setlength{\tabcolsep}{1pt}
\renewcommand{\arraystretch}{1.10}
\setlength{\DFARtablewidth}{\linewidth}
\begin{tabularx}{\linewidth}{@{}>{\hsize=1.06\hsize\centering\arraybackslash}X >{\hsize=1.12\hsize\centering\arraybackslash}X *{4}{>{\hsize=.955\hsize\centering\arraybackslash}X}@{}}
\toprule
\mbox{\textbf{Initial $K$}} & \mbox{\textbf{Page Rec.}$\uparrow$} & \textbf{ViDo} & \textbf{Slide} & \textbf{MMLong} & \textbf{Overall} \\
\midrule
1 & 71.58 & 59.98 & 43.27 & 27.54 & 43.52 \\
3 & 86.22 & 68.83 & 61.63 & 28.74 & 59.03 \\
\raggedright\DFARrowshade\makebox[\linewidth][c]{5} & \underline{87.74} & \textbf{71.45} & \textbf{65.89} & \textbf{32.17} & \textbf{62.80} \\
7 & \textbf{89.10} & \underline{69.70} & \underline{62.97} & \underline{30.59} & \underline{60.17} \\
\bottomrule
\end{tabularx}

  \caption{Effect of the initial retrieval scale $K$ on page recall and QA accuracy.}
  \label{tab:tab3}
\end{minipage}
\end{table*}

\begin{figure*}[!t]
  \centering
  \includegraphics[width=\textwidth]{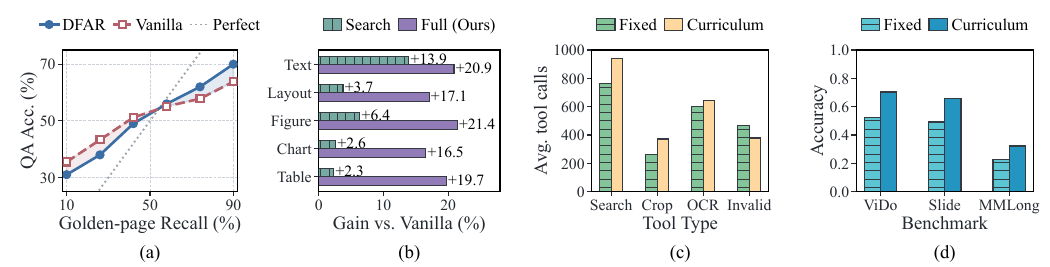}
  \caption{Mechanistic evidence for DFAR. (a) QA accuracy versus golden-page recall. (b) Gains over Vanilla by MMLongBench evidence type. (c) Tool calls under fixed and curriculum rewards. (d) Benchmark accuracy under the two reward schedules.}
  \label{fig:ablation}
\end{figure*}

\section{Experiments}
\label{sec:experiment}

\subsection{Experimental Setup}
\label{sec:experimental_settings}

\noindent\textbf{Datasets and evaluation.}
We evaluate DFAR on ViDoSeek~\cite{wang2025vidorag}, SlideVQA~\cite{tanaka2023slidevqa}, and MMLongBench~\cite{ma2024mmlongbench}, which cover single-/multi-hop questions and heterogeneous document evidence. Policy training uses only the SlideVQA training split; ViDoSeek and MMLongBench remain unseen and measure cross-benchmark transfer. We compare general-purpose VLMs, retrieval-augmented methods, and tool-learning agents under the same protocol. Skywork-Reward-V2-Llama-3.2-3B~\cite{liu2026skyworkrewardv2scalingpreferencedata} supplies semantic answer scores only for constructing the training reward and is not used to compute the reported evaluation metrics. The reported \textit{Overall} score is obtained from a single merged evaluation run across the three benchmarks. The ablation experiments use the same sample subset as this run. Dataset statistics, baseline configurations, and prompts appear in Appendices~\ref{supp:app:datasets}, \ref{supp:app:impl}, and~\ref{supp:app:prompts}.

\noindent\textbf{Implementation.}
We optimize Qwen3-VL-8B~\cite{Bai2025Qwen3VLTR} with GRPO~\cite{shao2024deepseekmath} in VERL~\cite{sheng2025hybridflow}, sampling five trajectories per instance over approximately 6.9K filtered SlideVQA examples. Search uses jina-embeddings-v4~\cite{gunther2025jina}: the initial call exposes the top-5 pages and each later call returns the top-1 page. Local text extraction uses PaddleOCR~\cite{cui2025paddleocrvlboostingmultilingualdocument} only on policy-selected regions. Appendices~\ref{supp:app:filter}--\ref{supp:app:impl} and~\ref{supp:app:prompts} detail filtering, training, and tool schemas. Table~\ref{tab:efficiency} reports inference efficiency.

\subsection{Main Results}
\label{subsec:performance_comparison}
\noindent\textbf{Overall performance without trajectory warm-up.}
DFAR achieves the highest \textit{Overall} score in Table~\ref{tab:main_results} (62.80), exceeding AgenticOCR by 2.17\% and its Qwen3-VL-8B backbone by 16.72\%. It ranks first on ViDoSeek (71.45), SlideVQA (65.89), and MMLongBench (32.17), with margins of 3.56\%, 0.79\%, and 1.85\% over the respective runners-up. Pixel-Reasoner, VRAG-RL, and AgenticOCR use expert or distilled trajectory SFT, whereas DFAR attains the strongest result without this warm-up. Its first-place results on the unseen ViDoSeek and MMLongBench, which differ in document length, layout density, and evidence composition, support transfer beyond the SlideVQA training distribution.

\noindent\textbf{Fine-grained grounding.}
Table~\ref{tab:main_breakdown} shows that DFAR leads the single-hop splits of ViDoSeek and SlideVQA. It exceeds Pixel-Reasoner by 5.74\% on ViDoSeek (69.77 versus 64.03) and VRAG-RL by 1.21\% on SlideVQA (70.52 versus 69.31). These gains are consistent with evidence-gated \texttt{crop} and \texttt{ocr}: after retrieving a relevant page, the policy can isolate a compact answer-bearing region. The larger ViDoSeek margin further indicates that page recall alone is insufficient on visually dense pages, where irrelevant text blocks and graphical elements can obscure small but decisive evidence.

\noindent\textbf{Cross-page and heterogeneous evidence.}
On the ViDoSeek multi-hop split, DFAR reaches 73.64 and outperforms MMSearch-R1 by 1.62\%, showing that its gains are not confined to single-page localization. The advantage is not uniform: on SlideVQA multi-hop, DFAR obtains 53.00, below Q-RAG's 55.96. On MMLongBench, however, DFAR ranks first for all five evidence types, with margins ranging from 0.40\% on charts to 0.90\% on figures. Taken together, the results support transfer across text, tables, charts, figures, and layouts while avoiding a claim of universal dominance on every reasoning split.

\begin{table}[t]
  \centering
  \footnotesize
  \setlength{\tabcolsep}{3.2pt}
  \renewcommand{\arraystretch}{1.08}
  \setlength{\DFARtablewidth}{\linewidth}
  \begin{tabular*}{\linewidth}{@{\extracolsep{\fill}}lcccc@{}}
  \toprule
  \textbf{Setting} & \textbf{Acc.} & \textbf{EM} & \textbf{Inv.}$\downarrow$ & \textbf{Tools/q}$\downarrow$ \\
  \midrule
  w/o $R_{\mathrm{use}}$ & 60.9 & 56.3 & 29.1 & \underline{4.7} \\
  w/o $R_{\mathrm{eff}}$ & \underline{61.5} & \underline{56.8} & \underline{28.6} & 5.9 \\
  w/o curriculum & 60.4 & 55.9 & 33.1 & 5.0 \\
  \DFARrowshade \textbf{DFAR(Ours)} & \textbf{62.8} & \textbf{58.2} & \textbf{27.2} & \textbf{4.3} \\
  \bottomrule
  \end{tabular*}
  \caption{Reward-component diagnostics. Acc. is semantic judge accuracy; EM is exact match; Inv. is the invalid-action rate; Tools/q is average tool calls per query.}
  \label{tab:reward_diag}

\end{table}

\begin{table}[t]
  \centering
  \footnotesize
  \setlength{\tabcolsep}{3.3pt}
  \renewcommand{\arraystretch}{1.08}
  \setlength{\DFARtablewidth}{\linewidth}
  \begin{tabular*}{\linewidth}{@{\extracolsep{\fill}}lcccc@{}}
  \toprule
  \textbf{Method} & \textbf{ViDo} & \textbf{Slide} & \textbf{MMLong} & \textbf{Overall} \\
  \midrule
  Q-RAG & 59.08 & 57.91 & 23.91 & 51.63 \\
  MMSearch-R1 & 62.24 & 58.83 & 25.47 & 53.51 \\
  Pixel-Reasoner & 62.71 & \underline{59.44} & 24.63 & 54.93 \\
  VRAG-RL & 62.93 & 57.06 & 22.79 & 52.26 \\
  AgenticOCR & \underline{63.41} & 58.27 & \underline{26.78} & \underline{55.49} \\
  \DFARrowshade \textbf{DFAR(Ours)}& \textbf{67.68} & \textbf{61.93} & \textbf{28.91} & \textbf{58.17} \\
  \bottomrule
  \end{tabular*}
  \caption{Judge-independent exact-match accuracy (\%). Overall uses the dataset-size weighting defined in the experimental setup.}
  \label{tab:em_results}
\end{table}

\subsection{Ablation and Robustness Analysis}
\label{subsec:ablation_study}

\noindent\textbf{Tools require a learned coordination policy.}
Table~\ref{tab:tab2} separates adding standard tools from learning to coordinate them. Under a fixed reward, extending \texttt{search} with \texttt{crop} and \texttt{ocr} improves accuracy by only 0.58\% (45.98 to 46.56). Thus, assembling a conventional Retrieve--Perception--Answer pipeline is not sufficient. With the same full action space, curriculum reward raises accuracy to 62.80 and reduces invalid calls from 33.12\% to 27.21\%. Compared with search-only curriculum training, full DFAR gains 4.59\% in accuracy for only 1.25\% in additional page recall, locating the benefit in evidence use rather than recall alone.

In Figure~\ref{fig:ablation}(a), DFAR's advantage grows to 6.2\% at 90\% golden-page recall, showing that local verification becomes increasingly important after sufficient page coverage is achieved. Figure~\ref{fig:ablation}(b) shows that \texttt{search} alone improves over Vanilla by 2.32--13.93\% across MMLongBench evidence types, whereas the full suite reaches gains of 16.54--21.39\%. The additional local tools are especially beneficial for tables and figures, adding 17.38\% and 15.03\% beyond search, respectively.

\noindent\textbf{Curriculum stabilizes cold-start tool learning.}
Relative to fixed reward, curriculum training increases valid \texttt{search}, \texttt{crop}, and \texttt{ocr} calls by 175, 109, and 43 on average, while reducing invalid calls by 89 (Figure~\ref{fig:ablation}(c)). It therefore does not merely encourage more interaction; it shifts exploration toward executable, evidence-seeking behavior. This change yields gains of 19.09\%, 16.76\%, and 9.42\% on ViDoSeek, SlideVQA, and MMLongBench over fixed-weight training (Figure~\ref{fig:ablation}(d)). Together, the results support the intended curriculum: first establish valid interaction, then learn answer-relevant perception, and finally emphasize end-task correctness.

\noindent\textbf{Long-document scale and noisy retrieval.}
Table~\ref{tab:tab3} varies the bounded initial evidence pool. Increasing $K$ from 1 to 5 raises overall page recall from 71.58 to 87.74 and accuracy from 43.52 to 62.80. At $K=7$, recall increases further to 89.10, yet accuracy falls on every benchmark and drops to 60.17 overall. Additional candidates can thus distract despite improving coverage, supporting a bounded evidence pool. DFAR uses $K=5$ with evidence-gated perception rather than full-document context expansion. This experiment evaluates candidate-set noise, not arbitrary OCR corruption.

\begin{table}[t]
  \centering
  \footnotesize
  \setlength{\tabcolsep}{2.8pt}
  \renewcommand{\arraystretch}{1.08}
  \setlength{\DFARtablewidth}{\linewidth}

  \begin{tabular*}{\linewidth}{
    @{\extracolsep{\fill}}
    l
    r@{\hspace{2pt}}r
    r@{\hspace{2pt}}r
    r
    @{}
  }
    \toprule
    \textbf{Method}
      & \multicolumn{2}{c}{\textbf{Latency}}
      & \multicolumn{2}{c}{\textbf{Tokens}}
      & \textbf{Tools/q} \\
    \cmidrule(lr){2-3}\cmidrule(lr){4-5}
      & \textbf{Sec.}$\downarrow$
      & \textbf{$\Delta$}$\downarrow$
      & \textbf{K}$\downarrow$
      & \textbf{$\Delta$}$\downarrow$
      & $\downarrow$ \\
    \midrule
    Vanilla
      & \textbf{47.52} & -- 
      & \textbf{11.3}  & --
      & -- \\
    Q-RAG
      & \underline{56.15} & +18.2\%
      & \underline{13.0}  & +15.0\%
      & -- \\
    MMSearch-R1
      & 62.64  & +31.8\%
      & 14.5   & +28.3\%
      & 1.6 \\
    Pixel-Reasoner
      & 104.21 & +119.3\%
      & 23.1   & +104.4\%
      & 5.2 \\
    AgenticOCR
      & 121.73 & +156.2\%
      & 26.6   & +135.4\%
      & 6.1 \\
    VRAG-RL
      & 143.85 & +202.7\%
      & 29.2   & +158.4\%
      & 6.8 \\
    \DFARrowshade
    DFAR
      & 96.45  & +103.0\%
      & 20.5   & +81.4\%
      & 4.3 \\
    \bottomrule
  \end{tabular*}

  \caption{Per-query efficiency on ViDoSeek. $\Delta$: relative increase
    over Vanilla (lower is better).}
  \label{tab:efficiency}
\end{table}

\noindent\textbf{Reward decomposition.}
Table~\ref{tab:reward_diag} separates the roles of answer-relevant perception, interaction cost, and curriculum scheduling. Removing $R_{\mathrm{use}}$ lowers accuracy from 62.8 to 60.9 and EM from 58.2 to 56.3, showing that final-answer supervision alone does not fully identify useful intermediate observations. Removing $R_{\mathrm{eff}}$ increases tool use from 4.3 to 5.9 calls per query while providing no accuracy gain, so the cost term suppresses redundant interaction rather than trading away task performance. Removing the curriculum causes the largest rise in invalid actions, from 27.2\% to 33.1\%, together with the lowest accuracy among these variants. These effects are complementary: $R_{\mathrm{use}}$ shapes where the policy inspects, $R_{\mathrm{eff}}$ controls how much it inspects, and the curriculum determines when these objectives become reliable during cold-start optimization.

\noindent\textbf{Judge-independent accuracy.}
Table~\ref{tab:em_results} applies strict exact match to normalized model responses. DFAR remains best on all three benchmarks and exceeds AgenticOCR by 2.68\% overall. Agreement between semantic and string-level evaluation indicates that the ranking is not an artifact of judge tolerance or preferred surface forms.

\noindent\textbf{Efficiency boundary.}
Table~\ref{tab:efficiency} shows that DFAR is slower than single-pass Vanilla and Q-RAG, but is faster and uses fewer tokens and tool calls than Pixel-Reasoner, AgenticOCR, and VRAG-RL. Compared with Pixel-Reasoner, it saves 7.76 seconds, 2.6K tokens, and 0.9 calls per query while achieving higher accuracy. DFAR improves the accuracy--cost trade-off but remains unsuitable for strict real-time applications.

\section{Conclusion}
\label{sec:conclusion}

We present DFAR, a demonstration-free agentic reinforcement learning framework for visually rich document question answering. Without expert trajectories or action-level SFT, DFAR coordinates page retrieval, local grounding, and OCR-based evidence extraction through evidence gating, decomposed rewards, and a dependency-aware curriculum. Experiments on ViDoSeek, SlideVQA, and MMLongBench show consistent gains over evaluated baselines in fine-grained grounding and multi-page evidence aggregation.

\section*{Acknowledgments}
This work was supported by grants from the National Natural Science Foundation of China (62522102, 62432001), the Beijing Natural Science Foundation (L247006), Young Elite Scientists Sponsorship Program of the Beijing High Innovation Plan  NO.20250747.

\bibliography{references_main}
\clearpage
\appendix
\setcounter{secnumdepth}{2}
\twocolumn[\centering\LARGE\bfseries Appendices\par\vspace{0.85em}]
\section{Curriculum and Reward Hyperparameters}
\label{supp:app:curriculum}

\newcounter{DFARlastTable}
\setcounter{DFARlastTable}{\value{table}}

The exact reward profiles used by the dependency-aware curriculum are listed
in Table~\ref{supp:tab:reward_hparams}.  The vectors follow the order
$(R_{\mathrm{fmt}},R_{\mathrm{per}},R_{\mathrm{ans}},R_{\mathrm{ret}})$;
the table also reports the transition points, sigmoid sharpness, and
action-dependent efficiency costs used in the main paper.

\setcounter{table}{0}
\begin{table}[!ht]
\centering
\small
\setlength{\tabcolsep}{3pt}
\renewcommand{\arraystretch}{1.08}
\centering
\caption{Additional curriculum and reward hyperparameters.}
\label{supp:tab:reward_hparams}
\begin{tabular*}{\linewidth}{@{\extracolsep{\fill}}lc@{}}
\toprule
\textbf{Parameter} & \textbf{Value} \\
\midrule
$\tau_1$ & 0.25 \\
$\tau_2$ & 0.8 \\
$k$ & 12 \\
$\mathbf{w}_0=(w_{\mathrm{fmt}},w_{\mathrm{per}},w_{\mathrm{ans}},w_{\mathrm{ret}})$ & [0.20,0.20,0.50,0.10] \\
$\mathbf{w}_1=(w_{\mathrm{fmt}},w_{\mathrm{per}},w_{\mathrm{ans}},w_{\mathrm{ret}})$ & [0.10,0.20,0.60,0.10] \\
$\mathbf{w}_2=(w_{\mathrm{fmt}},w_{\mathrm{per}},w_{\mathrm{ans}},w_{\mathrm{ret}})$ & [0.10,0.15,0.70,0.05] \\
$c(\texttt{search})$ & 3.0 \\
$c(\texttt{crop})$ & 1.0 \\
$c(\texttt{ocr})$ & 2.0 \\
\bottomrule
\end{tabular*}
\end{table}
\setcounter{table}{\value{DFARlastTable}}

\section{Experimental Details}
\label{supp:app:experimental_details}

\subsection{Datasets and Licensing}
\label{supp:app:datasets}
We summarize the licensing information and usage constraints of the datasets adopted in this work. Specifically, ViDoSeek and MMLongBench-Doc are made available under the Apache 2.0 License, while SlideVQA is released under the NTT Software Evaluation License, which permits use solely for non-commercial academic research and evaluation. We strictly adhere to the respective licensing requirements of all datasets and do not redistribute any third-party raw data.

\paragraph{Dataset details.}
We evaluate DFAR on three representative benchmarks spanning diverse visually-rich document question answering scenarios. These benchmarks are designed to cover complementary challenges, including cross-slide reasoning, fine-grained grounding in dense layouts, and long-context multimodal understanding. Specifically, SlideVQA~\cite{tanaka2023slidevqa} is used to assess reasoning over intertwined textual and diagrammatic content across multiple slides, making it a suitable testbed for evaluating evidence aggregation under fragmented visual context. ViDoSeek~\cite{wang2025vidorag} is adopted to examine fine-grained grounding in visually dense documents, where the model must accurately identify small yet decisive attributes that are often difficult to capture through coarse image-level inspection alone. We further include MMLongBench~\cite{ma2024mmlongbench} to evaluate performance on long multimodal documents, which requires the model to sustain reliable grounding and reasoning over extended contexts with dispersed evidence. The query statistics are summarized in Table~\ref{supp:tab:dataset_stats}.

\subsection{Training Data Filtering}
\label{supp:app:filter}

\begin{figure}[t]
  \centering
  \includegraphics[width=\columnwidth]{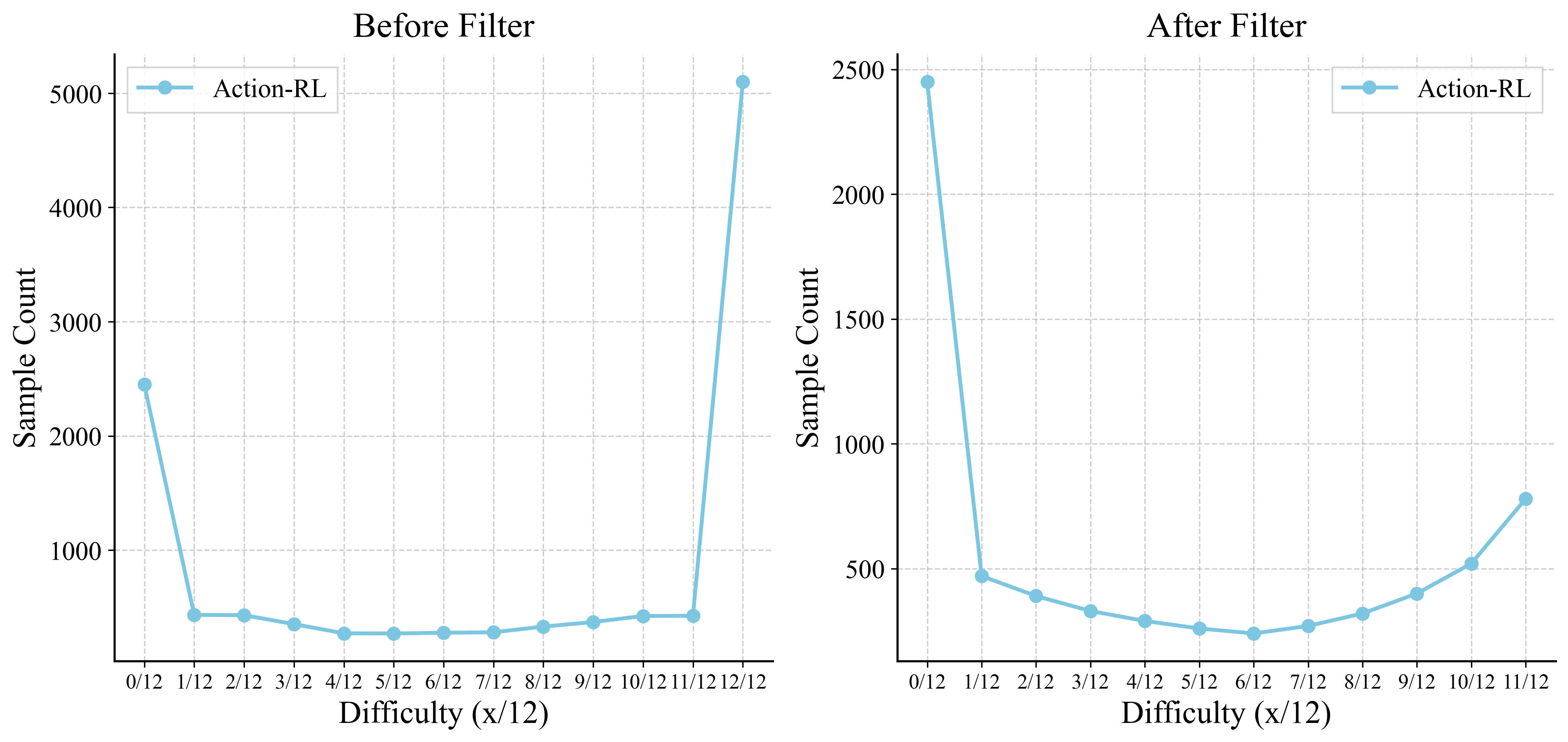}
  \caption{Sample-difficulty distribution before and after filtering. Filtering removes easy samples with consistently correct outputs, shifting training toward more challenging instances.}
  \label{supp:fig:figure5}
\end{figure}

During training, we generate twelve candidate completions for each sample via stochastic sampling and filter out instances for which all completions are correct, since such samples provide limited supervision for continued optimization. After filtering, approximately 6.9K samples are retained. This design allows training to focus on more challenging examples that require further improvement in tool-use behavior and answer generation. Figure~\ref{supp:fig:figure5} illustrates the sample-difficulty distribution before and after filtering.

\subsection{Implementation and Baselines}
\label{supp:app:impl}

All training and evaluation experiments were conducted on NVIDIA A800 GPUs. The detailed hyperparameters used during the training phase of DFAR are summarized in Table~\ref{supp:tab:training_hparams}.

\paragraph{Reward Function for GRPO Training.}
We follow the answer-reward definition in Eq.~\eqref{eq:answer_reward}. After a trajectory terminates, the reward model scores the predicted answer $\hat{y}$ against the ground-truth answer $y^\ast$ and returns a similarity score $J(\hat{y}, y^\ast)\in[0,1]$. During GRPO training, this continuous score is used directly as the answer reward:
\begin{equation}
R_{\mathrm{ans}}(\tau)=J(\hat{y}, y^\ast).
\label{supp:eq:grpo_ans}
\end{equation}
No additional thresholding or binarization is applied. The resulting $R_{\mathrm{ans}}$ is combined with the format, perception, and retrieval rewards in Eq.~\ref{eq:overall_reward}, and the relative contribution of each term is controlled by the curriculum schedule in Eq.~\ref{eq:curriculum}.

\paragraph{Retrieval Implementation Details.}
We utilize jina-embeddings-v4~\cite{gunther2025jina} to generate visual embeddings for document pages and queries. Using LlamaIndex, we implement a similarity-search-based retriever. Unless otherwise specified, the initial search step returns the top-$K$ page images as the evidence pool provided to the agent, while later search steps return only the top-1 page image for further refinement.

Table~\ref{supp:tab:retriever_metrics} reports the standalone performance of the raw jina-embeddings-v4 retriever, computed directly from similarity-search outputs before agent interaction. This is different from Table~\ref{tab:tab3} in the main paper, which reports the system-level golden-page recall of the initial evidence pool actually fed into the agent under different values of $K$. The two tables therefore use different evaluation targets and are not directly comparable.

\begin{table}[t]
\caption{Dataset statistics.}
\label{supp:tab:dataset_stats}
\centering
\footnotesize
\renewcommand{\arraystretch}{1.1}
\begin{tabular*}{0.52\columnwidth}{@{\hspace{8pt}}l@{\extracolsep{\fill}}r@{\hspace{8pt}}}
\toprule
\textbf{Dataset} & \textbf{Queries} \\
\midrule
SlideVQA         & 2020 \\
ViDoSeek         & 1142 \\
MMLongBench      & 1082 \\
\bottomrule
\end{tabular*}
\end{table}

\textbf{Baselines and Comparison Setup.} To demonstrate the effectiveness of our approach, we conduct a comparative analysis against a diverse set of robust baselines, encompassing  vision-language reasoning models and retrieval-augmented generation approaches.

Q-RAG~\cite{sorokin2025qraglongcontextmultistep} formulates long-context multi-step retrieval as value-based embedder training. Instead of fine-tuning the generator, it optimizes the retriever with reinforcement learning so that retrieval can be refined across multiple steps, providing a resource-efficient baseline for iterative evidence acquisition in complex question answering.

MetaEmbed~\cite{xiao2025metaembedscalingmultimodalretrieval} is a multimodal retrieval framework based on flexible late interaction. It appends a fixed number of learnable Meta Tokens during training and uses their contextualized representations as compact multi-vector embeddings at test time. Together with Matryoshka Multi-Vector Retrieval training, this design supports test-time scaling by allowing a controllable trade-off between retrieval quality and efficiency.

\begin{table}[t]
\caption{Training hyperparameters used in our GRPO optimization.}
\label{supp:tab:training_hparams}
\centering
\small

\setlength{\tabcolsep}{12pt} 
\renewcommand{\arraystretch}{1.05}

\begin{tabular}{lr}
\toprule
Epochs & 2 \\
Rollout batch size & 8 \\
Global batch size & 8 \\
Data type & bf16 \\
Learning rate & $1.0\times10^{-6}$ \\
Rollout temperature & 0.7 \\
Max prompt length & 40960 \\
Max response length & 28672 \\
$n_{\mathrm{agent}}$ (GRPO groups) & 5 \\
KL loss coef & 0.01 \\
PPO mini batch size & 32 \\
PPO micro batch size per GPU & 1 \\
Tensor model parallel size & 8 \\
GPU memory utilization & 0.45 \\
Max model length & 65536 \\
Max turns & 12 \\
\bottomrule
\end{tabular}
\end{table}

MMSearch-R1~\cite{wu2025mmsearchr1incentivizinglmmssearch} equips multimodal models with explicit search capabilities, enabling iterative retrieval and reasoning over external visual evidence. It utilizes a multi-step "search-and-verify" loop where the model generates search queries based on initial visual cues and refines its output as more granular evidence is retrieved.

Pixel-Reasoner~\cite{su2025pixel} explicitly encourages fine-grained pixel-space reasoning via curiosity-driven reinforcement learning. By rewarding the model for attending to high-entropy pixel regions that are critical for decision-making, it fosters a more localized and interpretable reasoning process compared to global-feature-based approaches.

VRAG-RL ~\cite{wangvrag} integrates reinforcement learning into the Visual Retrieval-Augmented Generation paradigm. It optimizes vision-perception-driven retrieval and reasoning through iterative policy improvement, specifically using reward signals to align the selection of visual documents with the final answer's correctness.

AgenticOCR ~\cite{wang2026agenticocrparsingneedefficient} treats Optical Character Recognition as an agentic task, utilizing an 8B parameter backbone to navigate and parse complex document layouts. By formulating OCR as a series of sequential tool-calling actions, it can autonomously zoom, crop, and re-read ambiguous text segments, significantly outperforming static OCR-augmented VLMs in document understanding.

\subsection{Additional Baseline Comparison Results}

\begin{table}[t]
\centering
\scriptsize
\setlength{\tabcolsep}{3pt}
\renewcommand{\arraystretch}{1.08}
\begin{tabular}{@{}lcccc@{}}
\toprule
Dataset & Recall@1 & Recall@3 & Recall@5 & MRR@5 \\
\midrule
ViDoSeek & 71.07 & 84.20 & 90.79 & 82.19 \\
SlideVQA & 75.86 & 83.15 & 92.73 & 87.63 \\
MMLongBench & 41.23 & 49.47 & 65.21 & 52.12 \\
\midrule
\textbf{Average} & 62.72 & 72.27 & 82.91 & 73.98 \\
\bottomrule
\end{tabular}
\caption{Retrieval performance of jina-embeddings-v4 on three datasets. Metrics are Recall@k and MRR@5 (\%).}
\label{supp:tab:retriever_metrics}

\end{table}

\begin{table*}[t]
\caption{Overall performance under automatic exact-match evaluation. The best results are highlighted in bold, and the second-best are \underline{underlined}.}
\label{supp:tab:em_results}
\centering
\scriptsize
\setlength{\tabcolsep}{1.6pt}
\renewcommand{\arraystretch}{1.05}
\begin{tabular*}{\linewidth}{@{\extracolsep{\fill}}l*{14}{c}@{}}
\toprule
\multirow{2}{*}{\textbf{Methods}} & \multirow{2}{*}{\textbf{Size}}
& \multicolumn{3}{c}{\textbf{ViDoSeek}}
& \multicolumn{3}{c}{\textbf{SlideVQA}}
& \multicolumn{6}{c}{\textbf{MMLongBench}}
& \multirow{2}{*}{\textbf{Overall}} \\
\cmidrule(lr){3-5} \cmidrule(lr){6-8} \cmidrule(lr){9-14}
& & Single & Multi & Overall
& Single & Multi & Overall
& TXT & TAB & CHA & FIG & LAY & Overall
& \\
\midrule

\multicolumn{15}{l}{\textit{\textbf{Vision-Language Reasoning Models (VLRMs)}}} \\
\midrule
Qwen3-VL~\cite{Bai2025Qwen3VLTR} & 8B
& 36.92 & 59.84 & 47.53
& 44.31 & 26.78 & 40.06
& 27.84 & 28.91 & 17.33 & 18.72 & 22.14 & 23.38
& 41.66 \\
InternVL3.5~\cite{wang2025internvl3} & 8B
& 38.47 & 60.15 & 48.11
& 40.86 & 24.03 & 36.79
& 15.92 & 16.41 & 12.28 & 14.67 & 15.84 & 14.62
& 38.51 \\
Qwen3.5-VL~\cite{Bai2025Qwen3VLTR} & 9B
& 37.18 & 60.42 & 47.81
& 45.12 & 27.06 & 40.41
& 28.16 & \underline{29.42} & 17.68 & 21.93 & 22.57 & 24.62
& 42.28 \\
Step3-VL~\cite{huang2026step3} & 10B
& 35.44 & 58.76 & 46.08
& 45.69 & 25.31 & 40.08
& 22.53 & 26.88 & 16.91 & 18.37 & 22.61 & 21.46
& 40.21 \\

\midrule

\multicolumn{15}{l}{\textit{\textbf{Multimodal Retrieval-Augmented Generation Methods (MRAGs)}}} \\
\midrule
Q-RAG~\cite{sorokin2025qraglongcontextmultistep} & 8B
& 54.62 & 65.11 & 59.08
& 62.48 & 50.63 & 57.91
& 25.44 & 19.83 & 19.46 & 20.88 & 17.94 & 23.91
& 51.63 \\
MetaEmbed~\cite{xiao2025metaembedscalingmultimodalretrieval} & 7B
& 56.31 & 66.48 & 61.02
& 60.54 & 47.33 & 53.88
& 26.77 & 21.24 & 22.18 & 21.96 & 18.67 & 24.16
& 52.35 \\
MMSearch-R1~\cite{wu2025mmsearchr1incentivizinglmmssearch} & 7B
& 55.87 & 68.07 & 62.24
& 63.75 & \textbf{51.42} & 58.83
& 27.49 & 22.81 & 23.74 & 22.56 & 19.95 & 25.47
& 53.51 \\

\midrule

\multicolumn{15}{l}{\textit{\textbf{Tool-Enhanced VLMs}}} \\
\midrule
Pixel-Reasoner~\cite{su2025pixel} & 7B
& 58.86 & 67.54 & 62.71
& 64.28 & 49.83 & \underline{59.44}
& 26.88 & 21.46 & 23.17 & 22.94 & 22.71 & 24.63
& 54.93 \\
VRAG-RL~\cite{wangvrag} & 7B
& 57.74 & \underline{68.42} & 62.93
& \underline{64.91} & 39.22 & 57.06
& 22.91 & 22.74 & 21.11 & 23.68 & 18.52 & 22.79
& 52.26 \\
AgenticOCR~\cite{wang2026agenticocrparsingneedefficient} & 8B
& \underline{59.37} & 67.98 & \underline{63.41}
& 63.72 & 48.16 & 58.27
& \underline{29.64} & 23.17 & \underline{24.95} & \underline{23.92} & \underline{23.48} & \underline{26.78}
& \underline{55.49} \\

\textbf{DFAR (Ours)} & 8B
& \textbf{65.31} & \textbf{70.44} & \textbf{67.68}
& \textbf{66.58} & \underline{51.11} & \textbf{61.93}
& \textbf{30.88} & \textbf{30.74} & \textbf{25.42} & \textbf{24.86} & \textbf{24.31} & \textbf{28.91}
& \textbf{58.17} \\
\bottomrule
\end{tabular*}
\end{table*}

\begin{table}[t]
\centering
\footnotesize
\setlength{\tabcolsep}{2.0pt}
\renewcommand{\arraystretch}{1.06}
\caption{Efficiency, token budget, and tool usage on ViDoSeek. Latency and token counts are averaged per query.}
\label{supp:tab:efficiency}
\begin{tabular}{@{}lccc@{}}
\toprule
\textbf{Method} & \textbf{Lat. (s)} & \textbf{Tok. (K)} & \textbf{Tools/q} \\
\midrule
Vanilla & 47.52 & 11.3 & -- \\
Q-RAG & 56.15 & 13.0 & -- \\
MMSearch-R1 & 62.64 & 14.5 & 1.6 \\
Pixel-Reasoner & 104.21 & 23.1 & 5.2 \\
AgenticOCR & 121.73 & 26.6 & 6.1 \\
VRAG-RL & 143.85 & 29.2 & 6.8 \\
\midrule
\textbf{DFAR} & \textbf{96.45} & \textbf{20.5} & \textbf{4.3} \\
\bottomrule
\end{tabular}
\end{table}

To complement the judge-based results in Table~\ref{tab:main_results} of the main paper, we further report automatic exact-match (EM) results in Table~\ref{supp:tab:em_results}. The two tables use different but internally consistent evaluation protocols. Table~\ref{tab:main_results} reports semantic answer quality under an LLM-as-judge protocol, which is more tolerant to semantically equivalent surface forms in free-form document question answering. Table~\ref{supp:tab:em_results} reports a stricter automatic metric that counts a prediction as correct only when it exactly matches the reference answer after the normalization used in our evaluation script.

All methods within Table~\ref{tab:main_results} are evaluated under the same judge-based protocol, and all methods within Table~\ref{supp:tab:em_results} are evaluated under the same EM protocol. We therefore use Table~\ref{tab:main_results} as the main comparison for semantic correctness and Table~\ref{supp:tab:em_results} as a robustness check under a stricter string-level criterion. As shown in Table~\ref{supp:tab:em_results}, the overall ranking trend remains broadly consistent with Table~\ref{tab:main_results}, indicating that the gains of DFAR are not tied to a single evaluator.

\subsection{Inference Latency of DFAR}
We report the average inference latency on the ViDoSeek dataset, measured by the end-to-end execution time required to generate the final answer for each query. To ensure a fair comparison, all methods are evaluated under the same experimental settings, as summarized in Table~\ref{supp:tab:efficiency}.

As observed from the results, the Vanilla model and traditional single-turn Retrieval-Augmented Generation methods exhibit lower inference latency, as they typically involve only a single forward pass of the LLM. However, as demonstrated in our main experiments, this speed advantage often comes at the expense of accuracy and fine-grained evidence grounding.

In contrast, agentic methods incur significantly higher latency due to multiple model calls and the execution of external tools such as image cropping and OCR. Our proposed DFAR framework achieves an average latency of 96.45 seconds. While this is higher than single-pass RAG methods, DFAR demonstrates superior efficiency compared to similar RL-based agentic baselines like Pixel-Reasoner and VRAG-RL. By dynamically adjusting rewards during training, DFAR learns to prioritize high-yield actions (e.g., \texttt{crop} and \texttt{ocr}) for evidence verification and avoids redundant search loops. Our ablation study further confirms that this strategy effectively reduces the invalid action rate by 5.91 percentage points. 

Overall, DFAR strikes a favorable balance between inference efficiency and reasoning capability. By integrating page-level retrieval and fine-grained perception into a unified decision-making process, the substantial performance gains  justify the reasonable time costs associated with multi-turn structured interactions.

\subsection{Core Controlled Ablations}
\label{supp:app:controlled_experiments}

We compare policies under a shared environment and then ablate individual reward components. Unless otherwise stated, all variants use the same Qwen3-VL-8B backbone,
document images, jina-embeddings-v4 retriever, PaddleOCR engine, initial top-5
retrieval, subsequent top-1 retrieval, maximum of 12 decisions, decoding
configuration, and evaluation scripts. 

\subsubsection{Policy Attribution under a Shared Environment}

This experiment isolates the value of learning the tool-use policy from the
value of the surrounding retrieval and OCR infrastructure. The fixed pipeline,
prompted agent, and learned policies receive the same evidence and inference
budget. Therefore, differences in Table~\ref{supp:tab:shared_environment_control}
can be attributed more directly to policy learning and reward design.

\begin{table*}[t]
\centering
\footnotesize
\setlength{\tabcolsep}{4.0pt}
\renewcommand{\arraystretch}{1.20}
\caption{Controlled comparison under
an identical backbone, retriever, OCR engine, page budget, action horizon, and
evaluator. Acc. is judge-based accuracy, EM is exact match, and Macro Avg. is
the unweighted mean over the three benchmarks. }
\label{supp:tab:shared_environment_control}
\begin{tabular*}{\linewidth}{@{\extracolsep{\fill}}lcccccccc@{}}
\toprule
\textbf{Policy variant} &
\multicolumn{2}{c}{\textbf{ViDoSeek}} &
\multicolumn{2}{c}{\textbf{SlideVQA}} &
\multicolumn{2}{c}{\textbf{MMLongBench}} &
\textbf{Macro Avg.} & \textbf{Tools/q} \\
\cmidrule(lr){2-3}\cmidrule(lr){4-5}\cmidrule(lr){6-7}
& Acc. & EM & Acc. & EM & Acc. & EM & & \\
\midrule
Fixed retrieve--crop/OCR--answer & 55.80 & 51.40 & 53.20 & 49.20 & 24.60 & 21.30 & 44.53 & 3.0 \\
Prompted ReAct-style agent & 59.40 & 54.90 & 56.80 & 52.40 & 26.10 & 22.70 & 47.43 & 5.8 \\
Answer-only GRPO & 62.70 & 58.00 & 59.30 & 54.60 & 27.80 & 24.10 & 49.93 & 5.2 \\
Fixed composite-reward GRPO & 52.36 & 48.30 & 49.13 & 44.90 & 22.75 & 19.95 & 41.41 & 4.9 \\
\textbf{DFAR with curriculum reward} & \textbf{71.45} & \textbf{67.68} & \textbf{65.89} & \textbf{61.93} & \textbf{32.17} & \textbf{28.91} & \textbf{56.50} & \textbf{4.3} \\
\bottomrule
\end{tabular*}
\end{table*}

\subsubsection{Reward Component and Credit-Assignment Ablation}

The final experiment tests whether each intermediate reward is necessary and
whether the maximum aggregation used for perception and retrieval provides
better credit than a simple mean. All variants use the same training budget and
overall reward scale. Evidence F1 measures agreement between the acquired
evidence and annotated answer-bearing evidence (Table~\ref{supp:tab:reward_credit_ablation}).

\begin{table*}[t]
\centering
\small
\setlength{\tabcolsep}{4.0pt}
\renewcommand{\arraystretch}{1.20}
\caption{Reward component and credit assignment ablations.}
\label{supp:tab:reward_credit_ablation}
\begin{tabular*}{\linewidth}{@{\extracolsep{\fill}}lccccc@{}}
\toprule
\textbf{Reward setting} & \textbf{Avg. Acc.} & \textbf{Avg. EM} &
\textbf{Evidence F1} & \textbf{Invalid $\downarrow$} & \textbf{Tools/q} \\
\midrule
w/o format reward & 59.8 & 55.2 & 61.4 & 34.8 & 4.9 \\
w/o perception reward & 60.9 & 56.3 & 57.6 & 29.1 & 4.7 \\
w/o retrieval reward & 59.6 & 55.0 & 60.8 & 30.4 & 5.2 \\
w/o efficiency term & 61.5 & 56.8 & 66.1 & 28.6 & 5.9 \\
Mean instead of max aggregation & 61.2 & 56.6 & 63.8 & 28.3 & 4.6 \\
\textbf{Full DFAR reward} & \textbf{62.8} & \textbf{58.2} & \textbf{67.4} & \textbf{27.2} & \textbf{4.3} \\
\bottomrule
\end{tabular*}
\end{table*}

\FloatBarrier
\subsection{Prompt Examples}
\label{supp:app:prompts}

Below we provide the prompt templates used in our experiments for baseline inference, DFAR rollout collection, and training reward computation. We report these prompts to make the model interfaces transparent and reproducible.

\begin{figure*}[tp]
  \centering
  \includegraphics[width=0.80\textwidth]{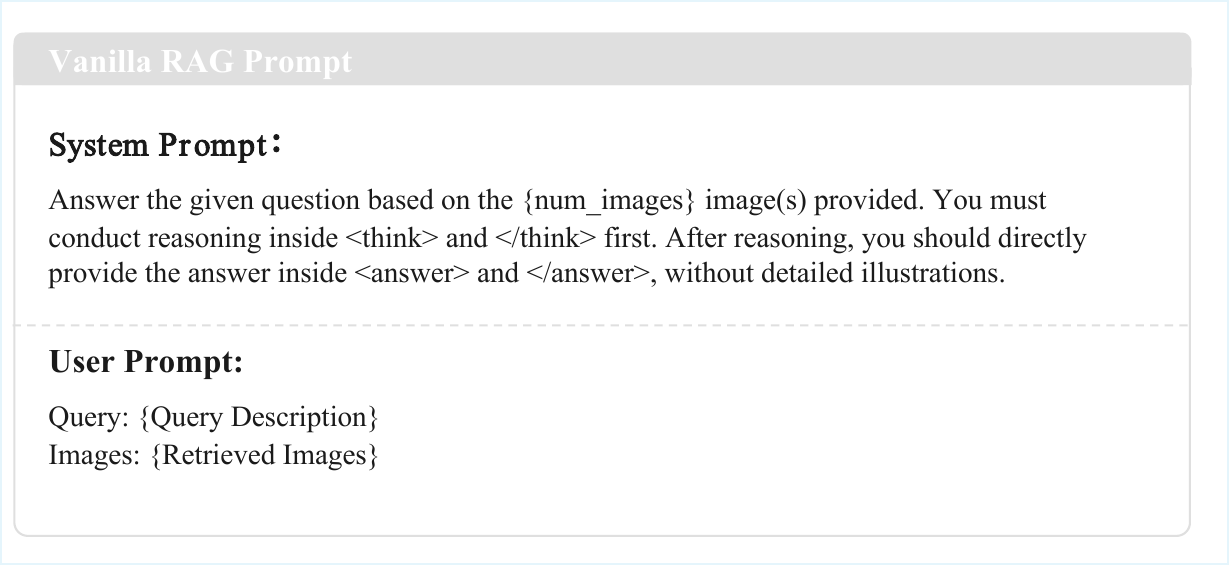}
  \caption{
  Prompt for the Vanilla baseline.
  }
  \label{supp:fig:vanilla}
\end{figure*}

Figure~\ref{supp:fig:vanilla} presents the Vanilla prompt, which requires the model to reason within \texttt{<think>} tags before producing the final answer. Figure~\ref{supp:fig:actionrl} shows the analysis prompt used only for candidate screening in Appendix~\ref{supp:app:filter}. This prompt is not involved in supervised fine-tuning (SFT), does not serve as a policy target, and is not utilized during test-time inference for DFAR. Figure~\ref{supp:fig:pixelreasoner} illustrates the PixelReasoner~\cite{su2025pixel} prompt, which adopts a function-call format and allows the model to invoke pixel-level image cropping through normalized bounding boxes. The prompts for VRAG-RL~\cite{wangvrag} and AgenticOCR~\cite{wang2026agenticocrparsingneedefficient} appear in Figures~\ref{supp:fig:vragrl}--\ref{supp:fig:agenticocr_page2}.

\vfill\newpage
\noindent Figures~\ref{supp:fig:dfar_page1} and~\ref{supp:fig:dfar_page2} present the DFAR prompt, which defines the executable JSON action interface used during rollout collection with the fields \texttt{think}, \texttt{action}, \texttt{arguments}, and \texttt{answer}. It specifies the structured output format, action-validity constraints, and lightweight usage heuristics for tool interaction. The prompt does not supply step-level demonstrations, expert trajectories, or supervised action labels; instead, the policy is optimized through reinforcement learning.

Figure~\ref{supp:fig:vlm} shows how Skywork-Reward-V2-Llama-3.2-3B scores an answer during training (Eq.~\eqref{eq:answer_reward}). The user turn contains the question and reference answer. The assistant turn contains the policy prediction. We apply the model's chat template to these two turns to obtain the input for the answer reward.

\begin{figure*}[tp]
  \centering
  \includegraphics[width=0.79\textwidth]{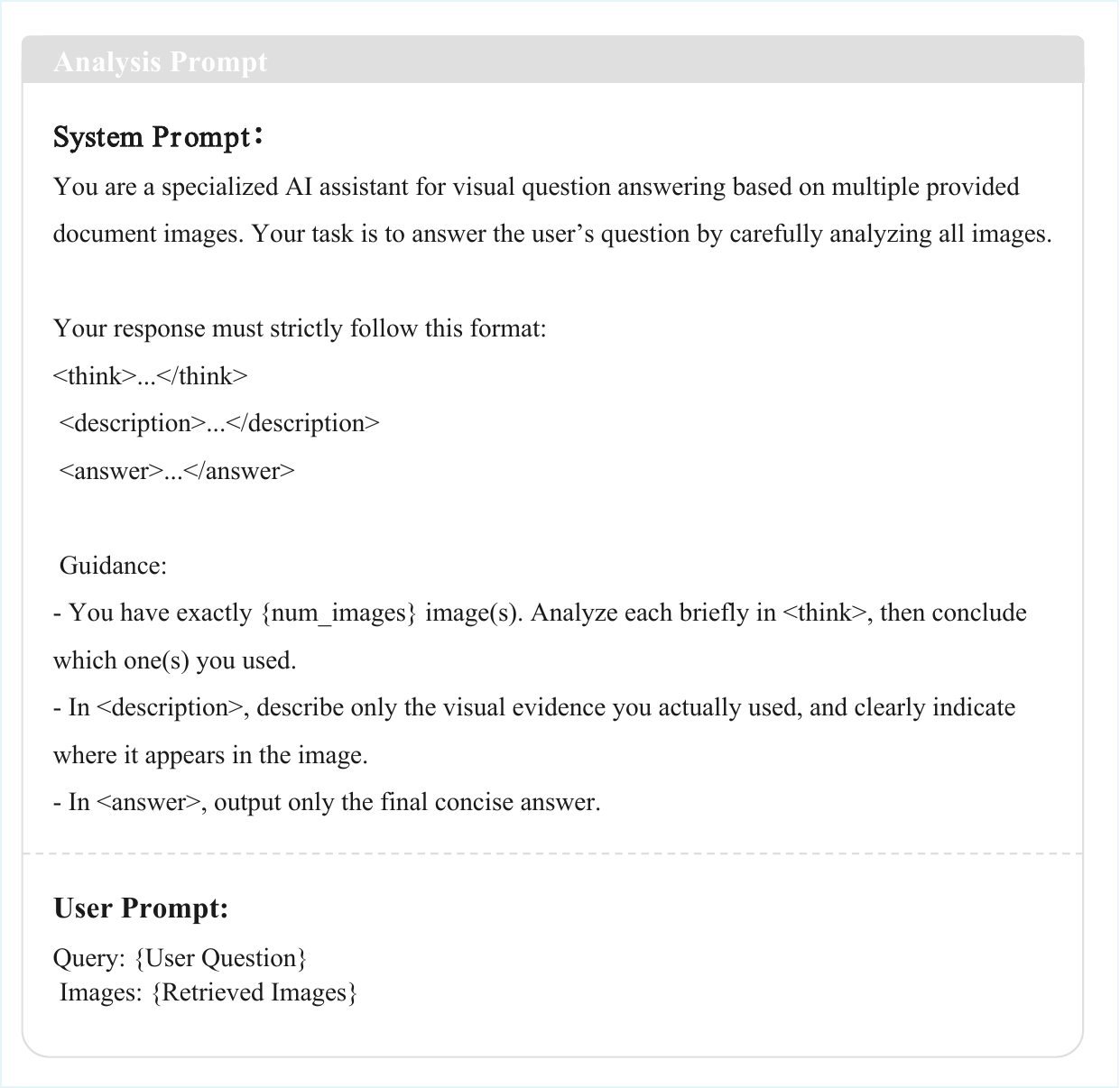}
  \caption{
  Analysis prompt for training data filtering.
  }
  \label{supp:fig:actionrl}
\end{figure*}

\begin{figure*}[tp]
  \centering
  \includegraphics[width=0.9\textwidth]{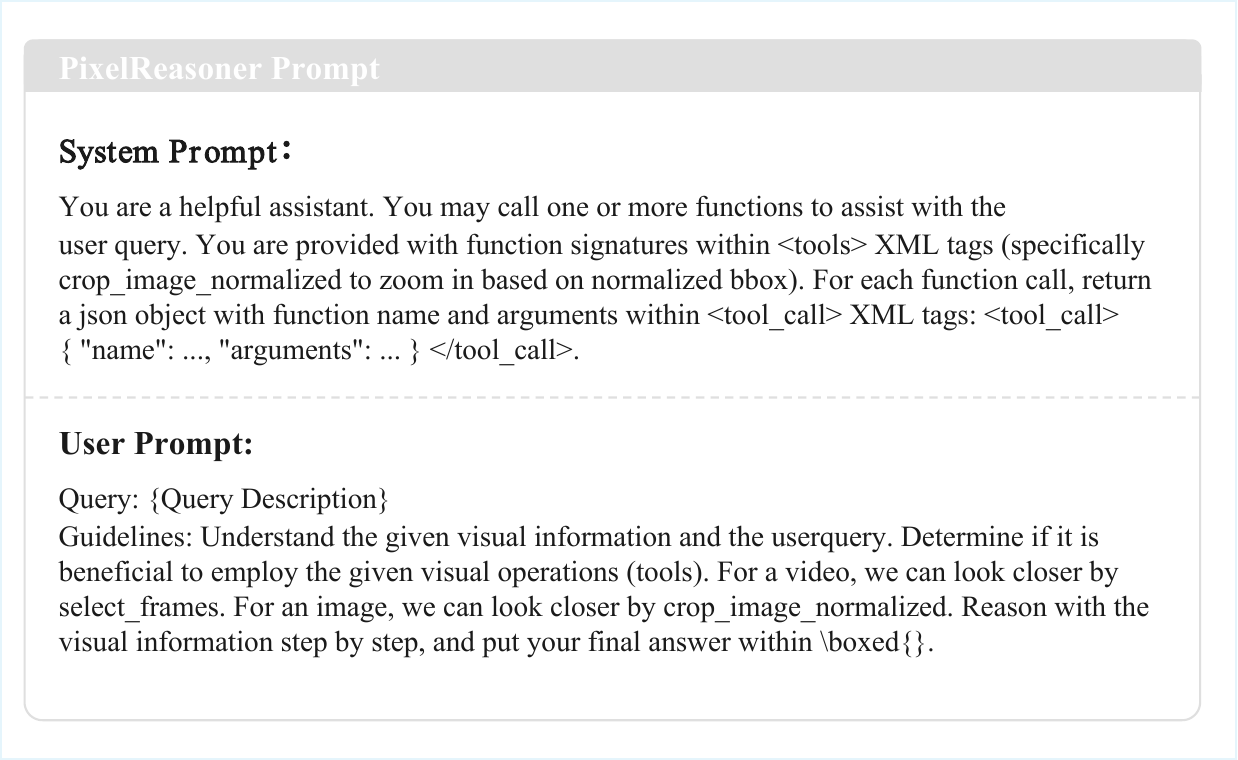}
  \caption{
  Prompt for Pixel-Reasoner.
  }
  \label{supp:fig:pixelreasoner}
\end{figure*}

\begin{figure*}[tp]
  \centering
  \includegraphics[width=0.9\textwidth]{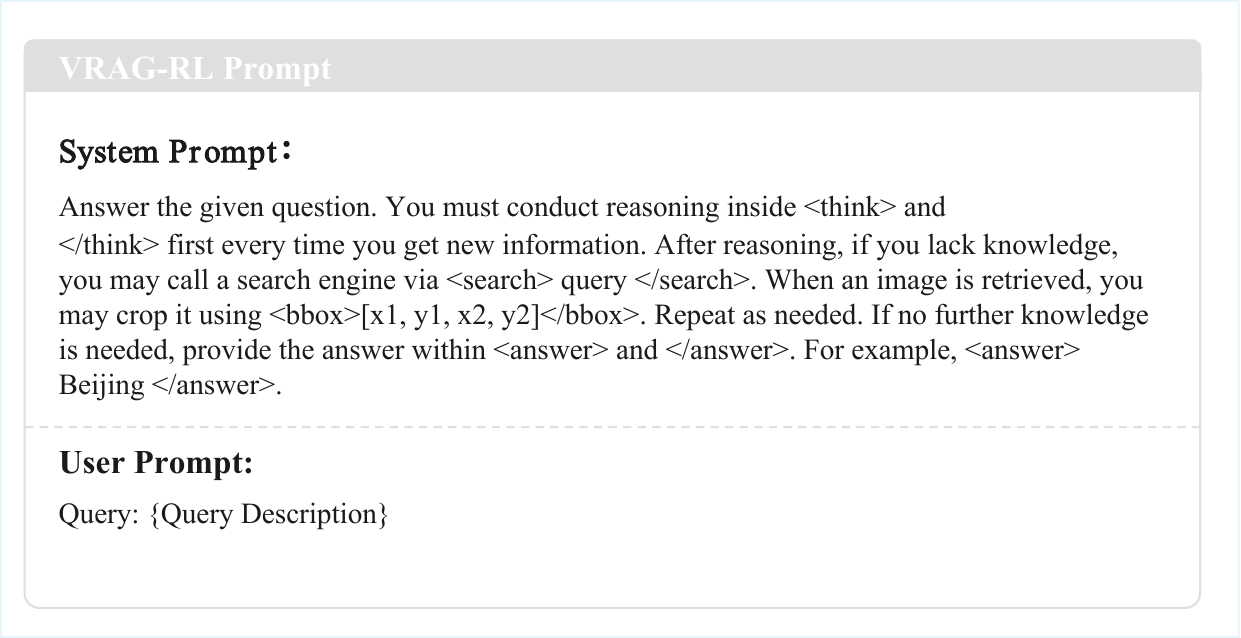}
  \caption{
  Prompt for VRAG-RL.
  }
  \label{supp:fig:vragrl}
\end{figure*}

\begin{figure*}[tp]
  \centering
  \includegraphics[page=1,width=0.9\textwidth,height=0.85\textheight,keepaspectratio]{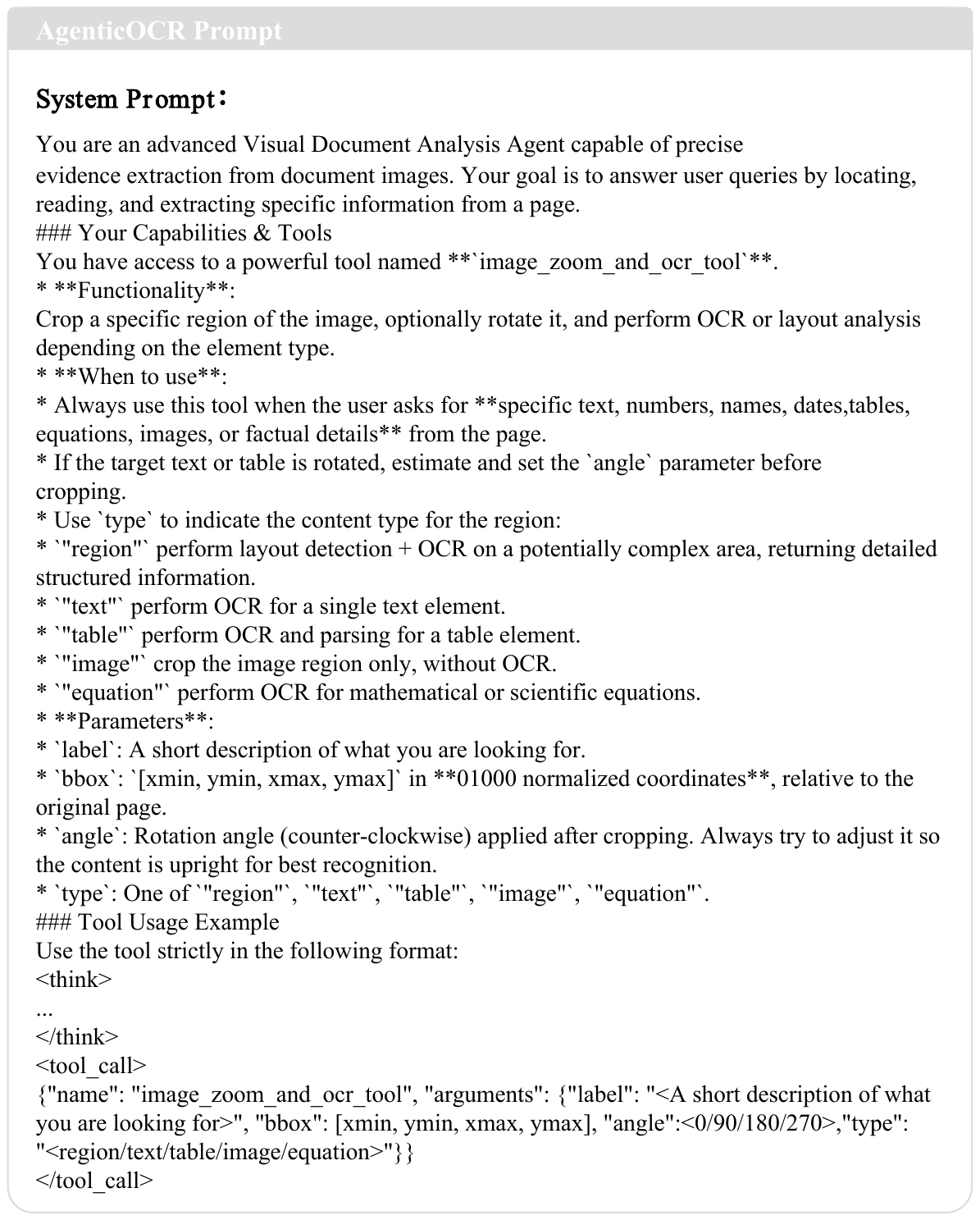}
  \caption{Prompt for AgenticOCR (page 1).}
  \label{supp:fig:agenticocr_page1}
\end{figure*}

\begin{figure*}[tp]
  \centering
  \includegraphics[page=2,width=0.9\textwidth,height=0.85\textheight,keepaspectratio]{figures/appendix/agenticocr.pdf}
  \caption{Prompt for AgenticOCR (page 2).}
  \label{supp:fig:agenticocr_page2}
\end{figure*}

\begin{figure*}[tp]
  \centering
  \includegraphics[page=1,width=0.9\textwidth,height=0.85\textheight,keepaspectratio]{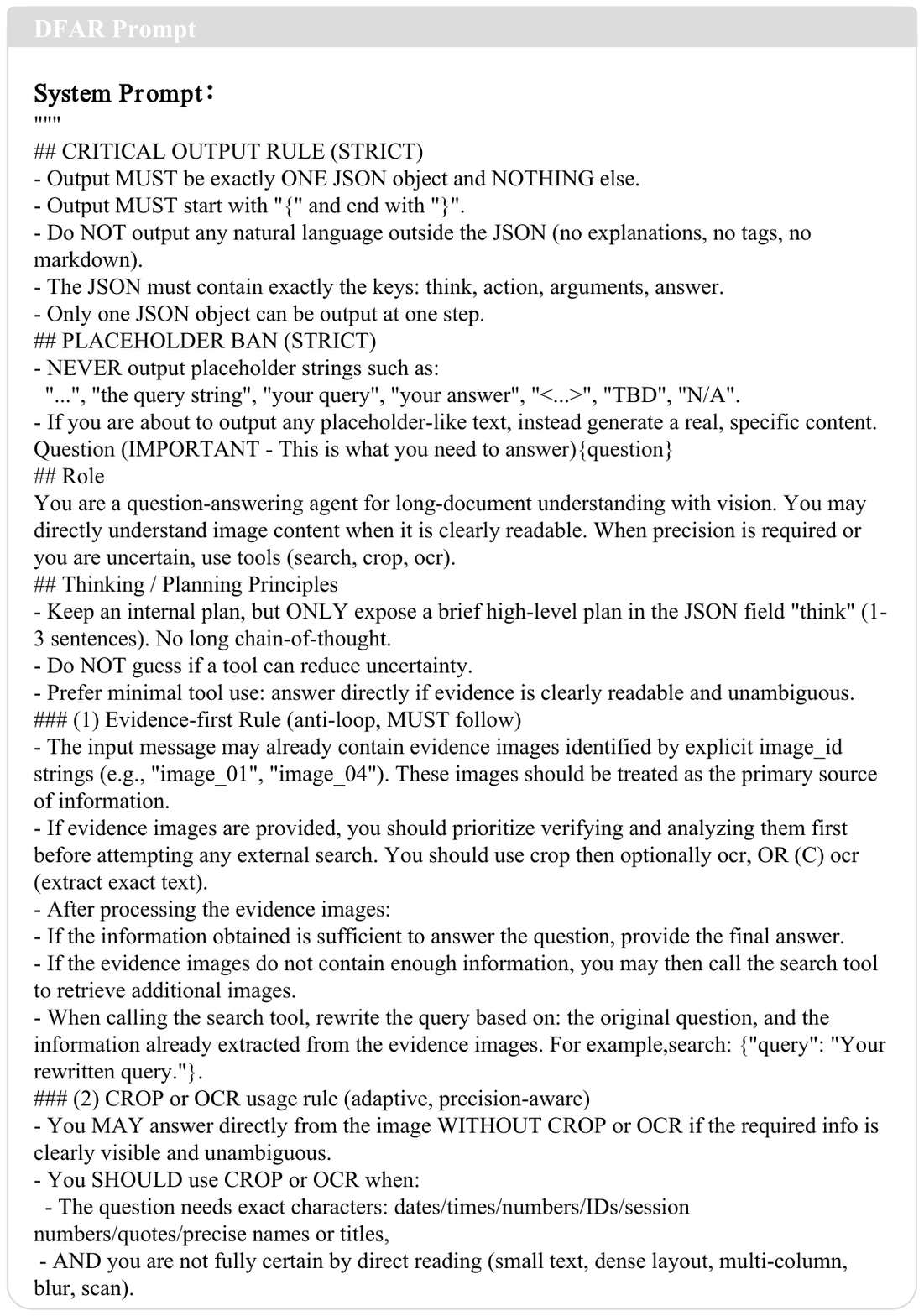}
  \caption{Prompt for DFAR (page 1).}
  \label{supp:fig:dfar_page1}
\end{figure*}

\begin{figure*}[tp]
  \centering
  \includegraphics[page=2,width=0.9\textwidth,height=0.85\textheight,keepaspectratio]{figures/appendix/dfar.pdf}
  \caption{Prompt for DFAR (page 2).}
  \label{supp:fig:dfar_page2}
\end{figure*}

\begin{figure*}[tp]
  \centering
  \includegraphics[width=0.9\textwidth]{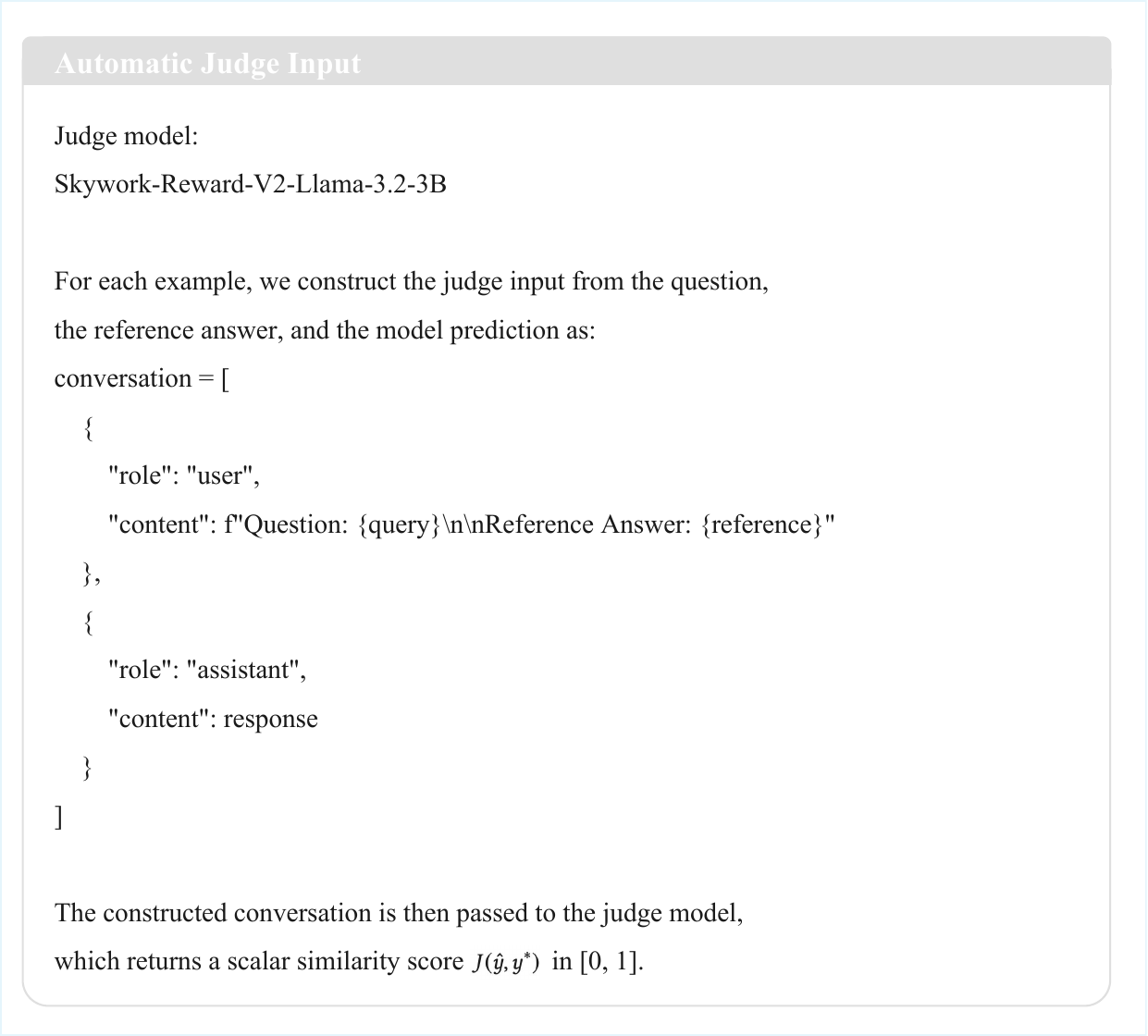}
  \caption{
  Input to Skywork for the training reward $R_{\mathrm{ans}}$ in Eq.~\eqref{eq:answer_reward}.
  }
  \label{supp:fig:vlm}
\end{figure*}

\clearpage
\raggedbottom
\section{Code and Reproduction Instructions}
\label{supp:app:code}

\lstnewenvironment{CodeBlock}{
  \lstset{
    basicstyle=\fontsize{7.75}{10}\selectfont\ttfamily,
    columns=fullflexible,
    keepspaces=true,
    showstringspaces=false,
    upquote=true,
    breaklines=true,
    breakatwhitespace=false,
    frame=single,
    framerule=0.25pt,
    rulecolor=\color{black!22},
    backgroundcolor=\color{black!2},
    framesep=3pt,
    xleftmargin=1pt,
    xrightmargin=1pt,
    aboveskip=0.55\baselineskip,
    belowskip=0.45\baselineskip
  }
}{}

Run the commands below from the root of the \textit{DFAR} repository
(\url{https://github.com/Zenithwaltzxystus/DFAR}). Raw benchmark documents are obtained
from their official sources and are not redistributed. The released code
implements the paper's strict JSON decision protocol, evidence-gated local
actions, top-5 initial retrieval, top-1 subsequent retrieval, and a maximum of
12 policy decisions per trajectory.

\subsection{Dataset Preprocessing}
\label{supp:app:code_preprocess}

\paragraph{Input organization.}
Each benchmark is represented by a JSON object containing an
\textit{examples} list. Every record contains \textit{uid}, \textit{query},
\textit{reference\_answer}, and \textit{meta\_info}. The metadata records the
PDF file name, one or more reference pages, and the benchmark-specific
reasoning and evidence labels. Page images use one-based names such as
\textit{DOCUMENT\_1.jpg} and are grouped by document stem:

\begin{CodeBlock}
Dataset/
  slidevqa_pdf_document/
    slidevqa.json  slidevqa_train.json  img/
  vidoseek_pdf_document/
    vidoseek.json  img/
  mmlongbench_pdf_document/
    mmlongbench.json  img/
\end{CodeBlock}

\paragraph{Initial evidence retrieval.}
\textit{scripts/top5imgs.py} embeds questions and page images with
jina-embeddings-v4, ranks the pages of the corresponding document by cosine
similarity, and writes the selected page names to \textit{top5\_images}. The
reported $K=5$ preprocessing is reproduced by:

\begin{CodeBlock}
python scripts/top5imgs.py \
  --datasets_root Dataset \
  --datasets slidevqa_pdf_document,\
vidoseek_pdf_document,mmlongbench_pdf_document \
  --model_path models/jina-embeddings-v4 \
  --device cuda:0 --top_k 5 \
  --image_batch_size 1 --text_batch_size 32 \
  --max_image_side 1024
\end{CodeBlock}

The same script accepts \textit{--json\_path} and \textit{--img\_dir} for one
dataset. Images are resized only when their longest side exceeds 1024 pixels;
the stored page identifiers remain tied to the original documents.

\paragraph{Training-set filtering.}
Policy optimization uses only the SlideVQA training split. Following the
paper, twelve stochastic candidate completions are generated for each source
example. \textit{scripts/filter\_slidevqa\_training.py} requires exactly twelve
unique Boolean judgments per UID and removes an example only when all twelve
candidates are correct:

\begin{CodeBlock}
python scripts/filter_slidevqa_training.py \
  --source Dataset/slidevqa_pdf_document/\
slidevqa_train.json \
  --candidate_judgments \
outputs/slidevqa_train_candidates.jsonl \
  --output data/slidevqa_filtered.json \
  --candidates_per_example 12
\end{CodeBlock}

Each JSONL judgment contains \textit{uid}, \textit{candidate\_id}, and the
Boolean field \textit{correct}. This procedure retains approximately 6.9K
training examples; it does not sample from ViDoSeek or MMLongBench, which are
kept unseen for cross-benchmark evaluation.

\paragraph{RL and evaluation records.}
\path{scripts/hf_dataset_convert.py} constructs the strict JSON action
prompt and converts unified records to the Parquet schema consumed by VERL.
It preserves the reference answer, document name, reference pages, reasoning
type, and evidence type in the reward and metadata fields:

\begin{CodeBlock}
python scripts/hf_dataset_convert.py \
  --input data/slidevqa_filtered.json \
  --source slidevqa \
  --output data/slidevqa_filtered.parquet

python scripts/hf_dataset_convert.py \
  --input data/slidevqa_refined.json \
  --source slidevqa --output data/slidevqa.parquet
python scripts/hf_dataset_convert.py \
  --input data/vidoseek.json \
  --source vidoseek --output data/vidoseek.parquet
python scripts/hf_dataset_convert.py \
  --input data/MMLongDoc.json \
  --source mmlongdoc \
  --output data/mmlongdoc.parquet
\end{CodeBlock}

The 2,020-query SlideVQA file is used for evaluation and is kept distinct from
\textit{slidevqa\_filtered.parquet}, the approximately 6.9K-example training
file. This separation prevents accidental optimization on the evaluation set.

\paragraph{Online retriever.}
For each benchmark, page images are placed in
\path{search_engine/corpus_<dataset>/img}. In
\textit{search\_engine/ingestion\_jina.py}, \textit{dataset\_dir} is set to the
corresponding corpus, after which one Jina embedding node is written per page:

\begin{CodeBlock}
python search_engine/ingestion_jina.py
python search_engine/search_slidevqa_api.py
curl SEARCH_URL/health
\end{CodeBlock}

The API exposes \textit{/search\_limited} and restricts each query to pages of
the example's source document. Training uses port 8005 in the supplied
launcher; evaluation can use another port, provided \textit{SEARCH\_URL} and
the running service agree. A separate service is started after switching the
corpus directory for ViDoSeek or MMLongBench.

\clearpage
\subsection{Training and Evaluation}
\label{supp:app:code_train_eval}

\paragraph{Model and reward components.}
The policy backbone is Qwen3-VL-8B-Thinking. Skywork-Reward-V2-Llama-3.2-3B
provides the continuous answer reward during training, and
jina-embeddings-v4 supports retrieval and evidence-answer relevance. Model
paths in the launchers are set to the corresponding local directories. The
OCR action invokes PaddleOCR only for the normalized region selected by the
policy; crop and OCR may reference only images already exposed in the context.

\paragraph{Full DFAR training.}
\path{examples/train_grpo_qwen3_vl_8b.sh} calls
\path{verl/verl/trainer/main_ppo_dfar.py}. The paper configuration uses
eight A800 GPUs, two epochs, global/rollout batch size 8, five trajectories per
question, PPO mini-batch size 32, learning rate $10^{-6}$, temperature 0.7,
top-$p=0.9$, tensor parallel size 8, KL coefficient 0.01, bf16, and a strict
12-decision horizon:

\begin{CodeBlock}
CUDA_VISIBLE_DEVICES=0,1,2,3,4,5,6,7 \
FIRST_TURN_TOP_K=5 \
CURRICULUM_ENABLED=true \
W_0='[0.50,0.20,0.20,0.10]' \
W_1='[0.60,0.10,0.20,0.10]' \
W_2='[0.70,0.10,0.15,0.05]' \
TAU_1=0.25 TAU_2=0.80 CURRICULUM_K=12.0 \
TOOLS_W_S=3.0 TOOLS_W_C=1.0 TOOLS_W_O=2.0 \
TOOLS_BUDGET=12 TOOLS_EMBED_ENABLED=true \
OPTIMIZER_OFFLOAD=True \
GPU_MEMORY_UTILIZATION=0.45 \
bash examples/train_grpo_qwen3_vl_8b.sh \
  trainer.total_epochs=2
\end{CodeBlock}

The launcher vectors use the internal order
$(R_{\mathrm{ans}},R_{\mathrm{fmt}},R_{\mathrm{per}},R_{\mathrm{ret}})$.
Reordering them to the manuscript order
$(R_{\mathrm{fmt}},R_{\mathrm{per}},R_{\mathrm{ans}},R_{\mathrm{ret}})$
recovers exactly the profiles in Appendix~\ref{supp:app:curriculum}. The action costs are 3, 1, and 2
for search, crop, and OCR, respectively; thus
$R_{\mathrm{eff}}=\exp[-(3n_s+n_c+2n_o)/12]$ in the full configuration.
Invalid decisions consume one of the 12 decisions, receive a corrective
observation, and contribute to the trajectory-level format reward rather than
being silently resampled.

\newpage
\paragraph{Checkpointing and logs.}
The launcher stores checkpoints under
\path{checkpoints/dfar/<experiment_name>/global_step_*}. If a compatible
checkpoint is found, the launcher can resume from the latest step; otherwise
it starts from the base model. Random seeds, resolved Hydra configuration,
software versions, and GPU identifiers should be retained with each run so
that the reported configuration can be reconstructed independently of the
online logger.

\paragraph{Multi-turn evaluation.}
\textit{examples/eval\_agent.sh} wraps
\textit{eval/eval\_agent\_full.py}. When \textit{CHECKPOINT\_DIR} contains a
sharded VERL checkpoint, the launcher attempts to merge it into Hugging Face
format before inference. A ViDoSeek run is configured as follows:

\begin{CodeBlock}
CUDA_VISIBLE_DEVICES=0,1,2,3,4,5,6,7 \
MODEL_PATH=models/Qwen3-VL-8B-Thinking \
BASE_MODEL_PATH=models/Qwen3-VL-8B-Thinking \
CHECKPOINT_DIR=checkpoints/dfar/<experiment_name> \
EVAL_DATA=data/vidoseek.parquet \
OUTPUT_DIR=outputs/vidoseek \
SEARCH_URL=SEARCH_LIMITED \
MAX_TURNS=12 FIRST_TURN_TOP_K=5 \
BATCH_SIZE=16 N_AGENT=1 \
TEMPERATURE=0.7 TOP_P=0.9 \
MAX_MODEL_LEN=40448 \
GPU_MEMORY_UTILIZATION=0.5 \
bash examples/eval_agent.sh
\end{CodeBlock}

SlideVQA and MMLongBench use \textit{data/slidevqa.parquet} and
\textit{data/mmlongdoc.parquet}, respectively, together with the matching
retrieval corpus and output directory. \textit{MAX\_SAMPLES=32} enables a
small diagnostic run without changing the interaction policy. The evaluator
writes per-example predictions and tool/retrieval traces to
\textit{results.json}, and normalized exact-match and aggregate diagnostics to
\textit{metrics.json}. Skywork is not invoked by this evaluator: the semantic
QA accuracy reported in the main paper is computed separately under the common
benchmark judge protocol, whereas these files provide predictions and
judge-independent diagnostics.

\paragraph{Output integrity checks.}
For every run, we verify that each active decision is one complete JSON object
with the four required fields; crop/OCR boxes satisfy
$0\leq x_1<x_2\leq1$ and $0\leq y_1<y_2\leq1$; local actions reference exposed
images; and trajectories contain at most 12 decisions. Retrieval statistics
de-duplicate repeated pages before computing the best per-search nDCG score,
matching the reward definition in the main paper.

\clearpage
\subsection{Ablation Configurations}
\label{supp:app:code_ablation}

All ablations retain the backbone, SlideVQA training split, optimizer, rollout
sampling, two-epoch schedule, and hardware configuration unless the named
factor requires a change. Separate experiment names and output directories are
used to prevent checkpoint or metric mixing.

\paragraph{Tool suite and reward schedule.}
The four configurations in Table~\ref{tab:tab2} of the main paper form a $2\times2$ design.
SEARCH-ONLY disables \textit{crop} and \textit{ocr} in the action validator and
prompt while preserving \textit{search} and \textit{answer}; FULL TOOLS uses
the released four-action interface. For either action space, the curriculum
run uses the full command above. The fixed-reward counterpart sets
\path{CURRICULUM_ENABLED=false} while keeping all other training settings
unchanged:

\begin{CodeBlock}
CURRICULUM_ENABLED=false \
bash examples/train_grpo_qwen3_vl_8b.sh \
  trainer.total_epochs=2
\end{CodeBlock}

Because the fixed mixture is handled by the reward manager when scheduling is
disabled, this switch must not be combined with changes to the data, tool
budget, or rollout horizon.

\paragraph{Reward-component diagnostics.}
For \emph{w/o $R_{\mathrm{use}}$}, set \textit{rel=0.0} immediately before
\textit{tools\_score} is computed in
\textit{RMManager.\_compute\_tools\_score}; keep the action costs and
efficiency multiplier unchanged. For \emph{w/o $R_{\mathrm{eff}}$}, retain the
evidence relevance term but set all action costs to zero, making the
exponential multiplier exactly one:

\begin{CodeBlock}
TOOLS_W_S=0 TOOLS_W_C=0 TOOLS_W_O=0 \
TOOLS_BUDGET=12 \
bash examples/train_grpo_qwen3_vl_8b.sh \
  trainer.total_epochs=2
\end{CodeBlock}

The \emph{w/o curriculum} row uses the fixed-reward command above. No
component ablation changes $R_{\mathrm{ans}}$, $R_{\mathrm{fmt}}$, retrieval
reward, answer model, or dataset split.

\newpage
\paragraph{Initial retrieval scale and noisy candidates.}
Table~\ref{tab:tab3} varies only the bounded first-turn evidence pool. The reported
$K\in\{1,3,5,7\}$ models are trained and evaluated independently:

\begin{CodeBlock}
for K in 1 3 5 7; do
  FIRST_TURN_TOP_K=$K \
  bash examples/train_grpo_qwen3_vl_8b.sh \
    trainer.total_epochs=2
done

FIRST_TURN_TOP_K=5 \
OUTPUT_DIR=outputs/vidoseek_k5 \
bash examples/eval_agent.sh
\end{CodeBlock}

The evaluation command is repeated for each $K$ with the matching checkpoint
and a distinct \textit{OUTPUT\_DIR}. Later policy-generated searches always
return top-1 evidence, so this comparison isolates the scale and distractor
noise of the initial candidate pool rather than changing the complete search
procedure.

\paragraph{Reported measures.}
For Table~\ref{tab:tab2}, page recall, semantic QA accuracy, and invalid-action rate are
computed from the same evaluation trajectories. Table~\ref{tab:tab3} additionally records
the dataset-level QA scores for every $K$. Table~\ref{tab:reward_diag} reports semantic accuracy,
normalized exact match, invalid-action rate, and mean tool calls per question.
This shared accounting ensures that a reward ablation cannot improve its
reported efficiency merely by omitting invalid or non-terminating trajectories.

\FloatBarrier

\end{document}